%% file: main.tex
\pdfoutput=1

\documentclass[11pt,a4paper]{article}

\PassOptionsToPackage{table}{xcolor}
\usepackage{amsmath}

\usepackage{polyu-vclab}

\usepackage{booktabs}
\usepackage{multirow}
\usepackage{tabularx}
\usepackage{array}
\usepackage{wrapfig}
\usepackage{subcaption}
\usepackage{algorithm}
\usepackage{algorithmic}
\usepackage[numbers,sort&compress]{natbib}
\input{math_commands}

\definecolor{NAGreen}{RGB}{226,239,218}

\setEyebrow{PolyU VCLab\,\textbullet\,Preprint 2026}
\setReportTag{Visual Computing Lab\,\textperiodcentered\,The Hong Kong Polytechnic University}

\papertitle{3DE-Agent: Toward Universal Instruction-Driven Agentic 3D Editing}

\paperauthors{%
  Liyi Chen\equalmark\affilmark{1}\quad
  Guowen Zhang\equalmark\affilmark{1}\quad
  Pengfei Wang\affilmark{1}\quad
  Zhiyuan Ma\affilmark{1}\quad
  Yuhui Wu\affilmark{1}\quad
  Lei Zhang\correspondmark\affilmark{1}%
}

\paperaffil{%
  \affilmark{1}\,The Hong Kong Polytechnic University
}

\papernotes{%
  \equalmark\,Equal contribution.\quad
  \correspondmark\,Corresponding author.\quad
  Contact: \href{mailto:liyi0308.chen@connect.polyu.hk}{liyi0308.chen@connect.polyu.hk}.%
}

\paperbadges{%
  \vclabbadgesolid{Project Page}{https://mt-cly.github.io/3DE-Agent_project_page/}\;%
  \vclabbadgesolid{Code}{https://github.com/PolyU-VCLab/3DE-Agent}%
}

\begin{document}

\maketitleVCLab

\begin{vclabAbstract}
\noindent\textbf{Abstract.}\;
Most existing 3D editing methods rely on either dedicated task-specific workflows or learned editing mappings that suffer from scarce paired 3D assets, thereby limiting their ability to support diverse and complex editing instructions. Agents offer a promising route toward a unified 3D editing interface through autonomous planning and dynamic tool composition.
However, the lack of functional tools tailored to 3D editing limits their ability to produce high-quality editing results. To address these challenges, we present \textbf{3DE-Agent}, which uses its own editing experience to identify functional gaps and improve reusable tools for subsequent tasks.
First, we propose \textbf{Feedback-Driven Tool Evolution}, which leverages the agent's reasoning capabilities to analyze execution issues and revise tool implementations through self-improvement, accumulating experience into reusable 3D editing functions. Second, to mitigate artifacts introduced by tool calls, we propose \textbf{Data-Driven Refiner Learning} to train a multi-view refinement model, named \textbf{Refiner}. The training data are constructed by 3DE-Agent itself from existing 3D scenes and used to supervise learning via hybrid-policy self-distillation.
Experiments demonstrate that 3DE-Agent supports both simple and complex editing instructions through a unified interface, while producing significantly better editing results than previous methods, even when they are dedicated to specific editing tasks.
\end{vclabAbstract}


\input{chapter/1_introduction}

\input{chapter/2_related_work}

\input{chapter/3_method}
\input{chapter/4_experiment}
\input{chapter/5_conclusion_limitation}

{\small
\bibliography{ref}
}

\appendix
\clearpage
\setcounter{table}{0}
\setcounter{equation}{0}
\setcounter{figure}{0}
\setcounter{algorithm}{0}
\renewcommand{\thetable}{\thesection.\arabic{table}}
\renewcommand{\theequation}{\thesection.\arabic{equation}}
\renewcommand{\thefigure}{\thesection.\arabic{figure}}
\renewcommand{\thealgorithm}{\thesection.\arabic{algorithm}}

\begin{center}
    {\LARGE\bfseries Appendix}
\end{center}
\vspace{0.5em}

\input{chapter/6_appendix}

\end{document}

%% file: math_commands.tex
\usepackage{amsmath,amsfonts,bm}

\def\eqref#1{equation~\ref{#1}}

\def\1{\bm{1}}

\DeclareMathAlphabet{\mathsfit}{\encodingdefault}{\sfdefault}{m}{sl}
\SetMathAlphabet{\mathsfit}{bold}{\encodingdefault}{\sfdefault}{bx}{n}



%% file: chapter/1_introduction.tex
\section{Introduction}
Instruction-driven 3D editing \cite{instructn2n,clipnerf,gaussianeditor} enables users to modify existing 3D scenes through natural-language instructions while maintaining visual quality and consistency across viewpoints, such as appearance modification~\citep{nerfart,vcedit,dge}, object removal~\citep{spinnerf,aurafusion}, and deformation~\citep{gemnr,cnsedit}.
To achieve this goal, one line of approaches designs dedicated workflows that explicitly manipulate 3D representations ($e.g.,$ NeRFs~\citep{nerf} and 3D Gaussians~\citep{3dgs}), under guidance from off-the-shelf multimodal models~\citep{clip,gaussianeditor,instructn2n,editsplat,c3editor}.
For example, Instruct-NeRF2NeRF~\citep{instructn2n} iteratively updates edited views from InstructP2P~\cite{instructpix2pix} to achieve 3D appearance modification, while SPIn-NeRF~\citep{spinnerf} combines multi-view segmentation and perceptual inpainting for object removal in NeRF scenes. 
Another line of approaches seek implicit and general editing mappings in latent or multi-view spaces~\citep{shap-editor,omni3dedit,tinker,edit3r}. 
ShapeEditor~\citep{shap-editor} guides general object-level editing in Shap-E~\citep{shape} latent space. Omni-3DEdit~\cite{omni3dedit} curates paired multi-view editing data to train a diffusion model that supports appearance modification, addition, and removal tasks.

\begin{figure}[htbp]
    \centering
    \includegraphics[width=0.72\linewidth]{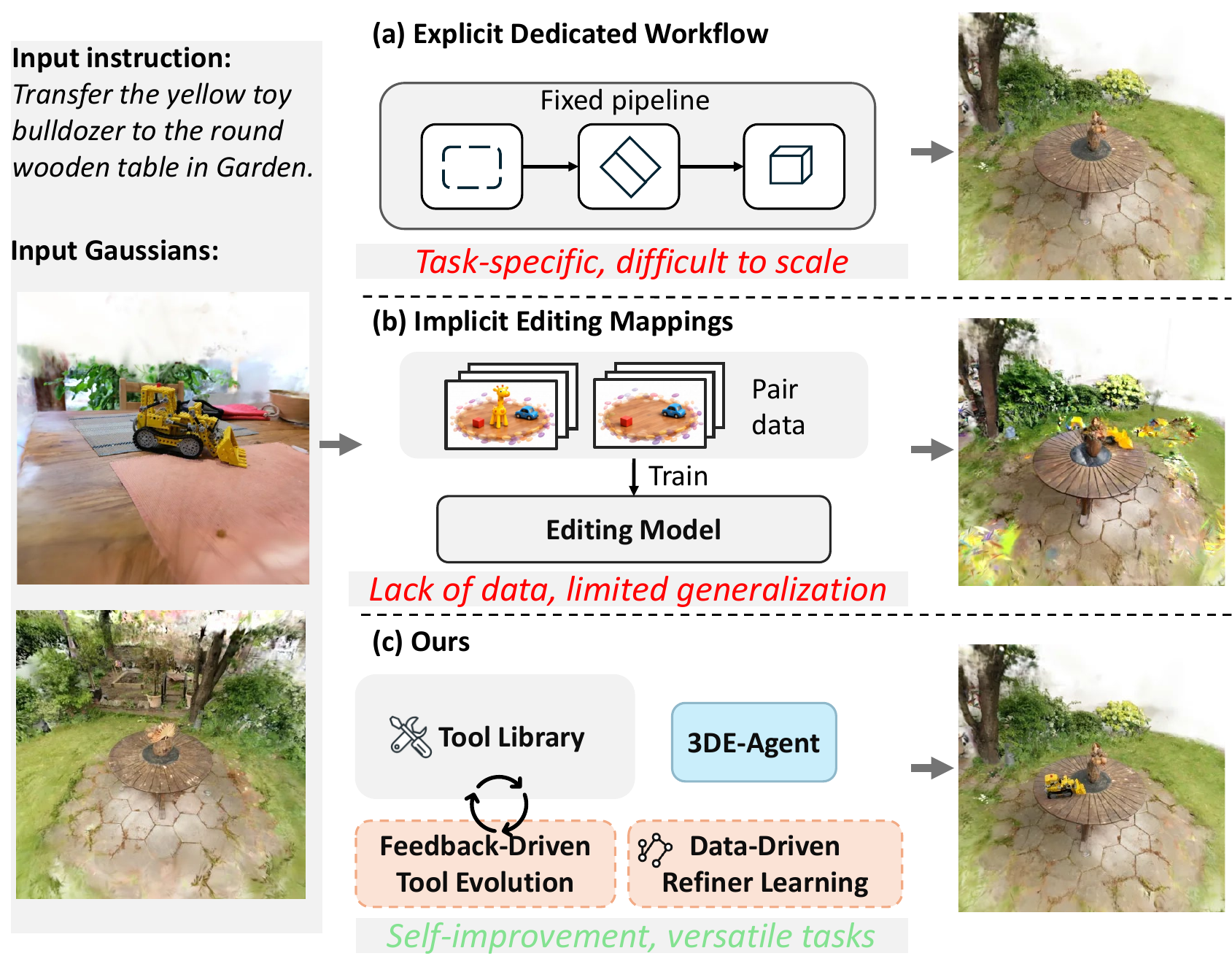}
    \caption{\textbf{Paradigms comparison.}
    (a) Explicit dedicated workflow~\cite{dge,gaussianeditor} is designed for a specific task, offering limited task coverage, 
    (b) Implicit editing mappings~\cite{shap-editor,omni3dedit} rely on limited paired 3D data suffering from task generalization.
    (c) Our 3DE-Agent dynamically composes tools to tackle versatile editing.}
    \label{fig:teaser}
\end{figure}

Although these two lines have achieved notable advances in 3D editing, they support only a limited set of editing tasks and fail to provide a universal instruction interface for users.
In explicit dedicated workflows, different editing tasks can differ substantially in both objectives and operation workflows, making it difficult to scale to cover diverse editing instructions. 
While implicit editing mapping has the potential to support more diverse and complex instructions, training such a universal model heavily relies on large-scale paired cross-task 3D editing data \cite{omni3dedit,mvinpainter, shap-editor}. Unfortunately, curating real and diverse paired 3D editing assets is extremely challenging, and existing 2D diffusion editing models~\citep{sd,instructpix2pix,qwenimage,cocoedit} remain limited in handling complex 3D-consistent instructions.

In this paper, we propose \textbf{3DE-Agent} to address these challenges through agentic tool composition and self-improvement. As illustrated in Fig.~\ref{fig:teaser}, 3DE-Agent maintains a 3D editing harness equipped with a library of fine-grained tools for functions such as 3D object localization and Gaussian merging. These tools are developed from off-the-shelf foundation models ($e.g.$, monocular depth estimators~\citep{da3,depthmaster} and segmentation models~\citep{sam3}) and explicit 3D operations to meet the functional requirements of 3D editing. Given a complex instruction, 3DE-Agent plans a sequence of tool calls, and executes them in order. It then verifies task completion and visual quality before returning the edited 3D asset.

To bridge the gap between off-the-shelf model capabilities and the functional requirements of 3D editing, 3DE-Agent uses its execution experience to identify and address deficiencies in its tool library.
Specifically, we first introduce
\textit{Feedback-Driven Tool Evolution}, which uses 3DE-Agent's reasoning capabilities to autonomously improve an initial tool library built from off-the-shelf models and operations. During the training stage, we design an \textit{Edit--Diagnose--Evolve} cycle in which 3DE-Agent inspects the edited 3D Gaussians, traces observed issues to the relevant tools, and revises their functional definitions or implementations. The agent reruns the editing task to evaluate the revisions and retains effective changes in the tool library. By repeating this cycle across different editing tasks, 3DE-Agent distills lessons from individual executions into reusable tools within its editing harness~\cite{harness2}.

Furthermore, 3DE-Agent empirically observes that these tools explicitly operating on 3D Gaussians often introduce artifacts, such as holes after object removal and blur after geometric deformation. Existing diffusion models~\cite{qwenimage,spinnerf} offer limited support for repairing these artifacts consistently across views. 
To address this issue, we propose \textit{Data-Driven Refiner Learning}, in which 3DE-Agent is employed to simulate diverse editing artifacts on 3D scenes reconstructed from  3D real datasets~\citep{co3d,dl3dv,wildrgbd}. 
We pair the resulting views with their clean counterparts to train a multi-view \textit{Refiner} via hybrid-policy self-distillation ~\citep{opsd}.  
Note that, unlike prior methods that learn implicit editing mappings suffering from the scarcity of paired source and edited 3D assets~\citep{omni3dedit}, \textit{Refiner} is trained to repair artifacts that arise when executing diverse editing instructions.

In summary, in this work we present \textbf{3DE-Agent}, which, to our best knowledge, is the first instruction-driven 3D Gaussians editing agent developed through self-improvement. We introduce two complementary mechanisms to improve the agent: \textit{Feedback-Driven Tool Evolution}, where 3DE-Agent performs \textit{Edit–Diagnose–Evolve} cycles to improve the tools used in subsequent tasks, and \textit{Data-Driven Refiner Learning}, which trains a multi-view refinement model on agent-generated pairs to repair artifacts. Experiments on diverse and complex 3D editing instructions demonstrate that 3DE-Agent outperforms prior methods in both task completion and visual quality.

%% file: chapter/2_related_work.tex
\section{Related Work}
\textbf{Explicit Dedicated Workflows.} Early 3D editing studies~\citep{editp23,vip3de,cmd, vcedit,dreameditor} often directly edit 3D representations, such as NeRFs~\citep{nerf} and 3D Gaussians~\citep{3dgs}. 
CLIP-NeRF~\citep{clipnerf}, NeRF-Art~\citep{nerfart}, Instruct-N2N~\citep{instructn2n}, and studies~\cite{gaussianeditor,editsplat,c3editor} typically rely on pre-trained 2D multimodal models~\citep{clip,instructpix2pix} to provide editing supervision within predefined workflows, thereby guiding the iterative update of the 3D representation~\citep{instructn2n}. 
This paradigm~\citep{editsplat,c3editor,editcast3d,intergsedit} has made considerable progress in 3D removal and object appearance editing~\citep{mvinpainter,painpainter}. 
However, most of these works target only specific and simple tasks and cannot be scaled to handle complex instructions.

\noindent\textbf{Implicit Editing Mappings.}
Efforts have been made to learn editing mappings in 3D latent spaces or multi-view spaces~\citep{tinker,edit3r,flusplat, vitronedit,3dlatte}. Powerful pre-trained 3D encoders~\citep{shape,pointe} and multi-view or camera-controllable generative priors~\citep{sd,seva,one2scene,omnicamera} enable direct learning of instruction-conditioned editing mappings in the encoded latent space. 
V2Edit~\citep{v2edit}, Pro3D-Editor~\citep{pro3deditor}, and DiGA3D~\citep{diga3d} instantiate this paradigm through render-edit-reconstruct, progressive view propagation, and geometry-aware inpainting, respectively.
While unified reasoning-and-generation frameworks have recently shown strong versatility in video visual effect creation~\citep{effectmaker}, and latent-space methods have the potential to support a broader range of 3D editing tasks~\citep{omni3dedit}, the scarcity of paired 3D editing assets~\citep{objaverse} and the limited understanding capabilities of base models still restrict most 3D approaches to object-level editing and make them difficult to scale and generalize.

\noindent\textbf{Self-Improvement.}
To improve agent from execution experience, SkillWeaver~\citep{skillweaver} turns web interactions into reusable APIs, while SkillRL~\citep{skillrl} jointly improves a skill library and the agent policy through reinforcement learning. At the agent-system level, the Darwin G\"odel Machine~\citep{darwin} evolves coding agents that modify their own code and evaluates the resulting variants on coding benchmarks. RRSI~\citep{rrsi} constrains how harness revisions are proposed and selected to reduce task overfitting. Harness$^2$~\citep{harness2} refines the execution harness for the current task and uses lessons from that process to improve how it revises harnesses for future tasks.
In 3D scene editing~\cite{vinedresser3d,nano3d,realm,muse}, DesignAgent3D~\citep{designagent3d} uses interaction to clarify user intent and ground edits in the scene, while AGE~\citep{age} composes modular skills and maintains memory across editing turns. We develop 3DE-Agent through self-improvement. 

\noindent\textbf{On-policy Distillation and Self-distillation.}  
In LLMs, OPD~\citep{opd} supervises student-generated trajectories with a teacher, while OPSD~\citep{opsd} uses the same model with privileged teacher context. In visual generation, OPSD-V~\citep{opsd-v}, D-OPSD~\citep{d-opsd}, and DiffusionOPSD~\citep{diffusionopsd} use self-distillation to improve generation quality or adaptation, while DiffusionOPD~\citep{diffusionopd}, Flow-OPD~\citep{flow-opd}, and DanceOPD~\citep{dance-opd} consolidate the capabilities of multiple experts into one model. 
Different from these works, we use OPSD to repurpose a generative model~\citep{seva} as a multi-view refinement model.

%% file: chapter/3_method.tex
\section{Method}
\label{sec:method}
3DE-Agent consolidates execution experience acquired during its reasoning process through explicit and implicit forms of improvement. We first introduce \textit{Feedback-Driven Tool Evolution} in Sec.~\ref{sec:tool_evolution}, which explicitly incorporates experience into tool implementations. We then present \textit{Data-Driven Refiner Learning} in Sec.~\ref{sec:model_evolution}, which implicitly incorporates experience into model parameters through training. Finally, Sec.~\ref{sec:editing_tools} describes how 3DE-Agent performs instruction-driven 3D editing.

\begin{figure}[htbp]
    \centering
    \includegraphics[width=\linewidth]{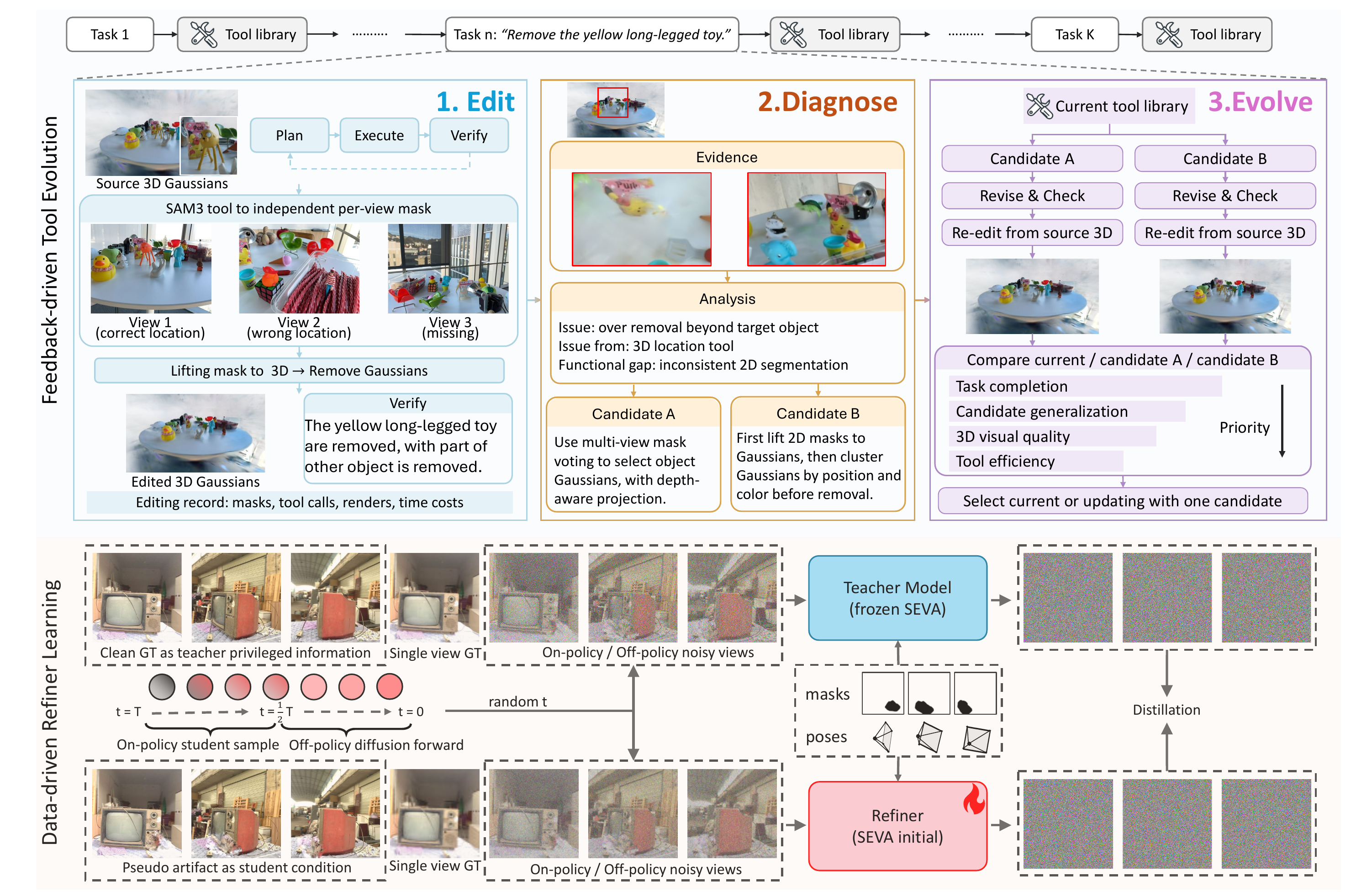}
    \caption{\textbf{Overview of 3DE-Agent.}
    \textbf{Top}: Feedback-Driven Tool Evolution follows an \textit{Edit--Diagnose--Evolve} cycle, with parallel candidate exploration within each task and sequential tool-library updates across tasks.
    \textbf{Bottom}: Data-Driven Refiner Learning trains a multi-view Refiner on agent-operated pseudo-paired data through hybrid-policy self-distillation, using clean views as privileged teacher information.
    The resulting tools and Refiner support subsequent instruction-driven 3D editing.}
    \label{fig:method}
\end{figure}

\subsection{Feedback-Driven Tool Evolution}
\label{sec:tool_evolution}
Directly employing the agent to invoke off-the-shelf models like SAM3~\citep{sam3} and TRELLIS.2~\citep{trellis2} as callable tools for 3D editing~\citep{age} can lead to suboptimal results~\cite{age}, as their capabilities may not fully meet the functional requirements of 3D editing.
For example, per-view applying SAM3 independently does not ensure consistent 3D object localization.

As illustrated in Fig.~\ref{fig:method}, we leverage the agent's own reasoning capabilities to bridge this gap between model capabilities and editing functions. Specifically, we first curate $K$ training tasks covering simple, compositional, and complex editing instructions, then introduce an \textit{Edit--Diagnose--Evolve} cycle. The agent sequentially traverses these tasks, using its execution records to diagnose functional gaps and revise tools. Accepted revisions are retained in the tool library and made available to subsequent tasks, allowing editing experience to accumulate across the sequence.

\noindent\textbf{Initialization.}
Following Harness$^2$~\citep{harness2}, we build 3DE-Agent around a VLM with fixed weights and design two harnesses. The first harness is designed to provide tools library and guide 3DE-Agent to perform \textit{Edit}. 
We initialize its callable tools built from off-the-shelf models ($e.g.,$ SAM3~\citep{sam3}, DA3~\citep{da3}, and TRELLIS.2~\citep{trellis2})  together with 3D operations ($e.g.,$rendering, depth warping, and reconstruction). 
The second harness guides the 3DE-Agent during \textit{Diagnose} and \textit{Evolve}. It helps 3DE-Agent to identify editing issues, revise tools, and consolidate experience from previous iterations. 
Both harnesses will evolve across iterations during training.

\noindent\textbf{Edit.}
Given the source 3D scene with editing instruction, 3DE-Agent performs the requested edit by composing currently available tools in harness. 
Specifically, the editing process consist of three stages of \textit{Plan--Execute--Verify}  to understand the instruction, invoke editing tools, and verify the result.
 This procedure is elaborated in Sec.~\ref{sec:editing_tools}. 
During training, besides the output edited Gaussians, we additionally collect the execution record containing intermediate results, including the order of tool calling, interim Gaussians, and detailed time costs. These data are taken into account for 3DE-Agent in \textit{Diagnose} and \textit{Evolve}.

\noindent\textbf{Diagnose.}
In \textit{Diagnose}, 3DE-Agent first inspects the edited Gaussians and identifies one primary issue, prioritizing \textit{whether the 3D edit is completed}, \textit{the quality of the completed edit}, and \textit{editing time} in that order.
Then, 3DE-Agent traces the primary issue to a specific substep or tool based on the execution record, and analyzes the underlying gap between the tool functional goal and implementation details. 
To explore different ways of improving the tool library, 3DE-Agent proposes two candidate revisions, both of which address the same primary issue and start from the current tool library.

To prevent overfitting to the current editing task, the candidate revisions proposed by 3DE-Agent are required to address the functional requirements of 3D editing and be reusable across different scenes and editing tasks.
Fig.~\ref{fig:method} presents examples of two candidate revisions, which are designed to achieve consistent 3D segmentation for general objects instead of a specific long-legged toy.

\noindent\textbf{Evolve.}
During \textit{Evolve}, 3DE-Agent implements these candidate revisions  separately, followed by simple local checks before full evaluation. 
Note that we do not restrict revisions to the internal implementation of existing tools. Instead, we allow the 3DE-Agent to merge tools with similar functionality, add new tools, and restructure existing tools.
Then, 3DE-Agent re-executes the current editing task from the original input using each of the two revised candidate tool libraries, and compares the candidate results with the original edited Gaussians.
The comparison measurement follows the same priority as in \textit{Diagnose}: task completion, editing quality, and full editing time.
Based on comparison results, 3DE-Agent retains either the current library or one of the two candidates for the next task.
Finally, 3DE-Agent updates the tool library by retaining either the current tool library or one of the candidates' revisions.

\noindent\textbf{Self-Improvement.}
3DE-Agent processes the training tasks sequentially. For each task, the agent explores candidate tool revisions through the \textit{Edit--Diagnose--Evolve} cycle. Each iteration accepts at most one tool-library update, which may include revisions to multiple tools. The selected library is then used to execute the next task, whose execution records inform subsequent revisions. By continually updating the tool library, 3DE-Agent gradually improves its ability to handle diverse and complex 3D editing tasks.

In addition, inspired by Harness$^2$~\citep{harness2}, we record the candidate revisions that are not adopted and summarize the reasons for their failure or rejection. When 3DE-Agent encounters similar issues in subsequent tasks, these experiences can guide it to explore alternative approaches.

\subsection{Data-Driven Refiner Learning}
\label{sec:model_evolution}
\label{sec:multiview_refinement}

Direct editing of 3D Gaussians can leave holes after object removal or floating Gaussians after deformation.
We train a multi-view \textit{Refiner} to repair such artifacts consistently across viewpoints.

\noindent\textbf{Agentic Pseudo-paired Data Curation.}
We reconstruct scenes from existing multi-view datasets~\citep{co3d,dl3dv,wildrgbd} as 3D Gaussians and retain their original observations as clean target views $\mathcal{I}_{\mathrm{gt}}=\{I_{\mathrm{gt}}^{i}\}_{i=1}^{N}$.
3DE-Agent applies its editing tools to simulate artifacts.
For example, an object is added to the scene and then incompletely removed, leaving residual object Gaussians.
We render the resulting scenes to obtain artifact-containing views $\mathcal{I}_{\mathrm{pseudo}}=\{I_{\mathrm{pseudo}}^{i}\}_{i=1}^{N}$, along with binary repair masks $\mathcal{M}=\{M^{i}\}_{i=1}^{N}$.
The repair masks indicate the affected regions and provide spatial guidance for the Refiner, as shown in Fig.~\ref{fig:method}.
Each artifact view is paired with its clean target view at the same camera pose $\mathcal{P}=\{P^{i}\}_{i=0}^{N}$, allowing the Refiner to learn consistent artifact repair across viewpoints.

\noindent\textbf{Hybrid-Policy Self-Distillation.}
Following Omni-3DEdit~\citep{omni3dedit}, we use pretrained SEVA~\citep{seva} as the backbone and adapt it using an OPSD objective~\citep{opsd}.
As illustrated in Fig.~\ref{fig:method}, we initialize a trainable student $f_S$ and a frozen teacher $f_T$ from SEVA.
The student receives conditions $c_S=\{\mathcal{I}_{\mathrm{pseudo}},I_{\mathrm{gt}}^{0},\mathcal{P},\mathcal{M}\}$, while the teacher receives $c_T=\{\mathcal{I}_{\mathrm{gt}},I_{\mathrm{gt}}^{0},\mathcal{P},\mathcal{M}\}$.
Here, $I_{\mathrm{gt}}^{0}$ is a clean reference view, and $\mathcal{I}_{\mathrm{gt}}$ serves as privileged information for the teacher.
Given the same noisy multi-view latent $\hat z_t$ at noise level $\sigma_t$, the student learns to match the teacher's prediction:
\begin{equation}
    \mathcal{L}_{\mathrm{OPSD}}
    =
    \mathbb{E}\left[
        \frac{1}{\sigma_t^2}
        \left\|
            f_S(\hat z_t,t;c_S)
            - \operatorname{sg}\!\left[f_T(\hat z_t,t;c_T)\right]
        \right\|^2
    \right],
    \label{eq:opsd_objective}
\end{equation}
where $\operatorname{sg}$ denotes stop-gradient.
Standard OPSD obtains $\hat z_t$ from the student rollout ($i.e.,$ diffusion sampling).
However, we observe that the student trajectory progressively deviates from the clean target during on-policy rollouts, causing the teacher's predictions to deteriorate in the later denoising steps.
A similar degradation of teacher guidance has been observed in LLMs~\citep{earlystop} as well.
To mitigate this issue, we introduce a hybrid-policy sampling strategy that combines on-policy student trajectories with off-policy noisy latents ($i.e.$, diffusion forward) obtained from clean targets.
Specifically, we revise $\hat z_t$ as:
\begin{equation}
    \hat z_t=
    \begin{cases}
        \operatorname{sg}(z_t^{\mathrm{on}}),
        & \frac{1}{2}T<t\leq T,\\
        z_{\mathrm{gt}}^{\mathrm{off}}+\sigma_t\epsilon,
        & 1\leq t\leq\frac{1}{2}T,
    \end{cases}
    \label{eq:hybrid_sampling}
\end{equation}
where $z_t^{\mathrm{on}}$ is obtained by online sampling from Gaussian noise, $z_{\mathrm{gt}}^{\mathrm{off}}$ is the clean target latent encoded from $\mathcal{I}_{\mathrm{gt}}$, and $\epsilon\sim\mathcal{N}(0,\mathbf{I})$ is the random Gaussian noise.

\noindent\textbf{Inference.}
We expose the trained student as a \textit{Refiner} tool to 3DE-Agent.
When 3DE-Agent  observes the artifacts during editing, it can invoke the Refiner to repair the affected regions.
The reference view $I_{\mathrm{gt}}^{0}$ is obtained using GPT-Image-2.5~\cite{gptimage25}, and the repair masks are rendered from the 3D Gaussians to be repaired.
We retain the refined pixels within the masks and preserve the original pixels elsewhere, then reconstruct the Gaussian scene from the refined views and registered camera poses.

\subsection{Applying 3DE-Agent to 3D Editing}
\label{sec:editing_tools}

Given a source Gaussian scene and an instruction, 3DE-Agent follows a \textit{Plan--Execute--Verify} loop.

\noindent\textbf{Plan.}
The agent interprets the instruction together with the current scene, identifies the content to be edited or preserved, and establishes an initial plan. It can inspect rendered views and camera poses or use segmentation and localization tools to examine the target object. The agent may also extract an object for closer inspection. The initial plan can be revised when subsequent observations reveal a more suitable sequence of operations.

\noindent\textbf{Execute.}
The agent selects and composes tools to carry out the planned operations. After each call, it inspects the result and may accept it, retry with adjusted arguments, or revise the tool sequence. The harness retains tool calls and intermediate results as context for subsequent decisions. The tools expose editing functions at a level that allows the agent to compose operations without managing their internal implementations. For example, an object generation tool returns a 3D object, while a transformation tool adjusts its scale or rotation according to the supplied parameters.

\noindent\textbf{Verify.}
The agent inspects multi-view renders to check instruction completion and visual quality, including object placement, interactions, and visible inconsistencies. If an issue cannot be resolved by a local adjustment, it resumes from the beginning or an intermediate editing state. It may adjust the edited Gaussians, revise its plan, or invoke the \textit{Refiner} when artifacts require multi-view repair. The agent returns the edited Gaussians in the target scene's coordinate system or reports failure. This verification procedure is used during tool evolution, candidate replays, and inference.

Please refer to \textbf{Supplementary Material} for more details of Tool Evolution and Refiner.

%% file: chapter/4_experiment.tex
\section{Experiments}
\label{sec:experiments}

\subsection{Experimental Setup}
\label{sec:experimental_setup}

\noindent\textbf{Benchmarks.}
We construct a benchmark of 40 editing tasks on diverse publicly available 3D scenes, covering simple atomic instructions (addition, removal, appearance, and deformation) and complex instructions (composition, under-specified, cross-scene, and multimodal editing).
We also construct $K=30$ training tasks for tool evolution, using different instructions and scenes from the test set.
During evaluation, the evolved tool library is fixed.
We additionally evaluate the Refiner on the 360-USID object removal benchmark~\citep{aurafusion}.
Please refer to the \textbf{Supplementary Material} for more experimental details, including the training and test instructions.

\noindent\textbf{Metrics.}
We evaluate editing results using CLIP directional similarity (CLIP-D)~\citep{clip}, the image aesthetic assessment score DeQA~\citep{deqa}, and a VLM-based evaluation with Claude Opus 5.5. The VLM assesses instruction completion, scene plausibility, and scene quality. On 360-USID, we report PSNR and LPIPS~\cite{lpips} to evaluate the Refiner.

\noindent\textbf{Implementation Details.}
We use GPT-5.6-Sol~\citep{gpt5} as the VLM of 3DE-Agent.
During the Refiner training, we adopt a 20-step sampling schedule.
We construct 10K pseudo-paired training samples in total.
The Refiner is trained for 6K iterations using AdamW with a batch size of 8.
Following Omni-3DEdit~\citep{omni3dedit}, we adopt the same multi-view input setting and process up to 10 artifact views per sample.

\subsection{Comparison with Previous Methods}
\label{sec:comparison}

\noindent\textbf{Quantitative Comparison.}
Tab.~\ref{tab:3deagent_comparion} compares 3DE-Agent with previous methods across both simple and complex instructions.
Green cells indicate tasks that a method does not conceptually support, although its results are still evaluated. DGE~\citep{dge} and MVInpainter~\citep{mvinpainter} are designed for specific editing tasks, while TIP-Editor~\citep{tipeditor}, RL3DEdit~\citep{rl3dedit}, and Omni-3DEdit~\citep{omni3dedit} support a wider range of edits.
In comparison, 3DE-Agent natively supports all listed instruction types by agentic tool calling. Besides, it achieves the highest score across almost all terms in CLIP-D and Claude score, indicating the potential of 3DE-Agent to perform editing instructions with higher visual quality.

\begin{table}[htbp]
\centering
\caption{\textbf{Quantitative comparison on our 3D editing benchmark.}
We evaluate methods on both simple atomic and complex editing instructions
using CLIP-D, DeQA, and Claude Opus 5.5, denoted by C, D, and V, respectively.
Green cells indicate tasks that a method does not conceptually support;
scores are nevertheless computed and reported for comparison.}
\label{tab:3deagent_comparion}
\setlength{\tabcolsep}{1.3pt}
\renewcommand{\arraystretch}{1.18}
\small
\resizebox{\linewidth}{!}{%
\begin{tabular}{l|ccc|ccc|ccc|ccc||ccc|ccc|ccc|ccc}
\toprule
\multirow{3}{*}{\textbf{Method}}
& \multicolumn{12}{c||}{\textbf{Simple Atomic Instructions}}
& \multicolumn{12}{c}{\textbf{Complex Instructions}} \\
\cmidrule(lr){2-13} \cmidrule(lr){14-25}
& \multicolumn{3}{c|}{\textbf{Add}}
& \multicolumn{3}{c|}{\textbf{Remove}}
& \multicolumn{3}{c|}{\textbf{Appearance}}
& \multicolumn{3}{c||}{\textbf{Deform}}
& \multicolumn{3}{c|}{\textbf{Composition}}
& \multicolumn{3}{c|}{\textbf{Under-spec.}}
& \multicolumn{3}{c|}{\textbf{Cross-scene}}
& \multicolumn{3}{c}{\textbf{Multimodal}} \\
& C & D & V & C & D & V & C & D & V & C & D & V
& C & D & V & C & D & V & C & D & V & C & D & V \\
\midrule

DGE~\citep{dge}
& \cellcolor{NAGreen}0.044 & \cellcolor{NAGreen}3.335 & \cellcolor{NAGreen}2.89
& \cellcolor{NAGreen}0.011 & \cellcolor{NAGreen}2.984 & \cellcolor{NAGreen}2.33
& 0.145 & 3.252 & 3.56
& \cellcolor{NAGreen}0.002 & \cellcolor{NAGreen}\textbf{3.547} & \cellcolor{NAGreen}2.83
& \cellcolor{NAGreen}0.089 & \cellcolor{NAGreen}\textbf{3.556} & \cellcolor{NAGreen}2.75
& \cellcolor{NAGreen}0.028 & \cellcolor{NAGreen}2.849 & \cellcolor{NAGreen}2.92
& \cellcolor{NAGreen}0.027 & \cellcolor{NAGreen}3.229 & \cellcolor{NAGreen}2.83
& \cellcolor{NAGreen}0.066 & \cellcolor{NAGreen}3.485 & \cellcolor{NAGreen}3.17 \\

MVInpainter~\citep{mvinpainter}
& 0.034 & 3.103 & 2.56
& 0.074 & 2.789 & 1.83
& \cellcolor{NAGreen}0.151 & \cellcolor{NAGreen}2.687 & \cellcolor{NAGreen}1.83
& \cellcolor{NAGreen}0.015 & \cellcolor{NAGreen}2.917 & \cellcolor{NAGreen}1.94
& 0.162 & 2.823 & 2.67
& \cellcolor{NAGreen}0.027 & \cellcolor{NAGreen}2.478 & \cellcolor{NAGreen}1.58
& \cellcolor{NAGreen}0.021 & \cellcolor{NAGreen}2.931 & \cellcolor{NAGreen}1.75
& \cellcolor{NAGreen}0.079 & \cellcolor{NAGreen}2.713 & \cellcolor{NAGreen}2.25 \\

TIP-Editor~\citep{tipeditor}
& 0.044 & 3.336 & 2.50
& 0.033 & 2.952 & 2.00
& 0.174 & 2.975 & 2.83
& \cellcolor{NAGreen}\textbf{0.032} & \cellcolor{NAGreen}3.089 & \cellcolor{NAGreen}2.50
& 0.130 & 2.599 & 2.33
& \cellcolor{NAGreen}0.005 & \cellcolor{NAGreen}2.848 & \cellcolor{NAGreen}2.00
& 0.022 & 2.779 & 1.50
& 0.087 & 2.896 & 2.42 \\

Omni-3DEdit~\citep{omni3dedit}
& 0.052 & 2.798 & 2.50
& 0.035 & 2.396 & 1.39
& 0.123 & 2.769 & 2.50
& \cellcolor{NAGreen}-0.008 & \cellcolor{NAGreen}2.888 & \cellcolor{NAGreen}2.33
& 0.089 & 2.648 & 2.08
& \cellcolor{NAGreen}0.021 & \cellcolor{NAGreen}2.405 & \cellcolor{NAGreen}2.00
& \cellcolor{NAGreen}0.054 & \cellcolor{NAGreen}2.699 & \cellcolor{NAGreen}2.75
& \cellcolor{NAGreen}0.072 & \cellcolor{NAGreen}2.879 & \cellcolor{NAGreen}2.67 \\

RL3DEdit~\citep{rl3dedit}
& 0.080 & 2.925 & 2.61
& 0.066 & 2.672 & \textbf{2.67}
& 0.188 & 2.709 & 3.06
& 0.007 & 3.046 & 2.44
& 0.145 & 2.924 & 2.92
& \cellcolor{NAGreen}\textbf{0.042} & \cellcolor{NAGreen}2.471 & \cellcolor{NAGreen}2.58
& \cellcolor{NAGreen}0.033 & \cellcolor{NAGreen}2.692 & \cellcolor{NAGreen}1.92
& \cellcolor{NAGreen}0.064 & \cellcolor{NAGreen}2.950 & \cellcolor{NAGreen}3.00 \\

\midrule
\textbf{3DE-Agent (Ours)}
& \textbf{0.180} & \textbf{3.711} & \textbf{4.17}
& \textbf{0.088} & \textbf{3.155} & 2.50
& \textbf{0.247} & \textbf{3.435} & \textbf{4.17}
& 0.030 & 3.513 & \textbf{3.11}
& \textbf{0.187} & 3.407 & \textbf{3.83}
& 0.010 & \textbf{3.472} & \textbf{4.17}
& \textbf{0.078} & \textbf{3.637} & \textbf{4.17}
& \textbf{0.149} & \textbf{3.521} & \textbf{4.25} \\

\bottomrule
\end{tabular}%
}
\end{table}

\begin{figure}[htbp]
\centering
\includegraphics[width=0.95\linewidth]{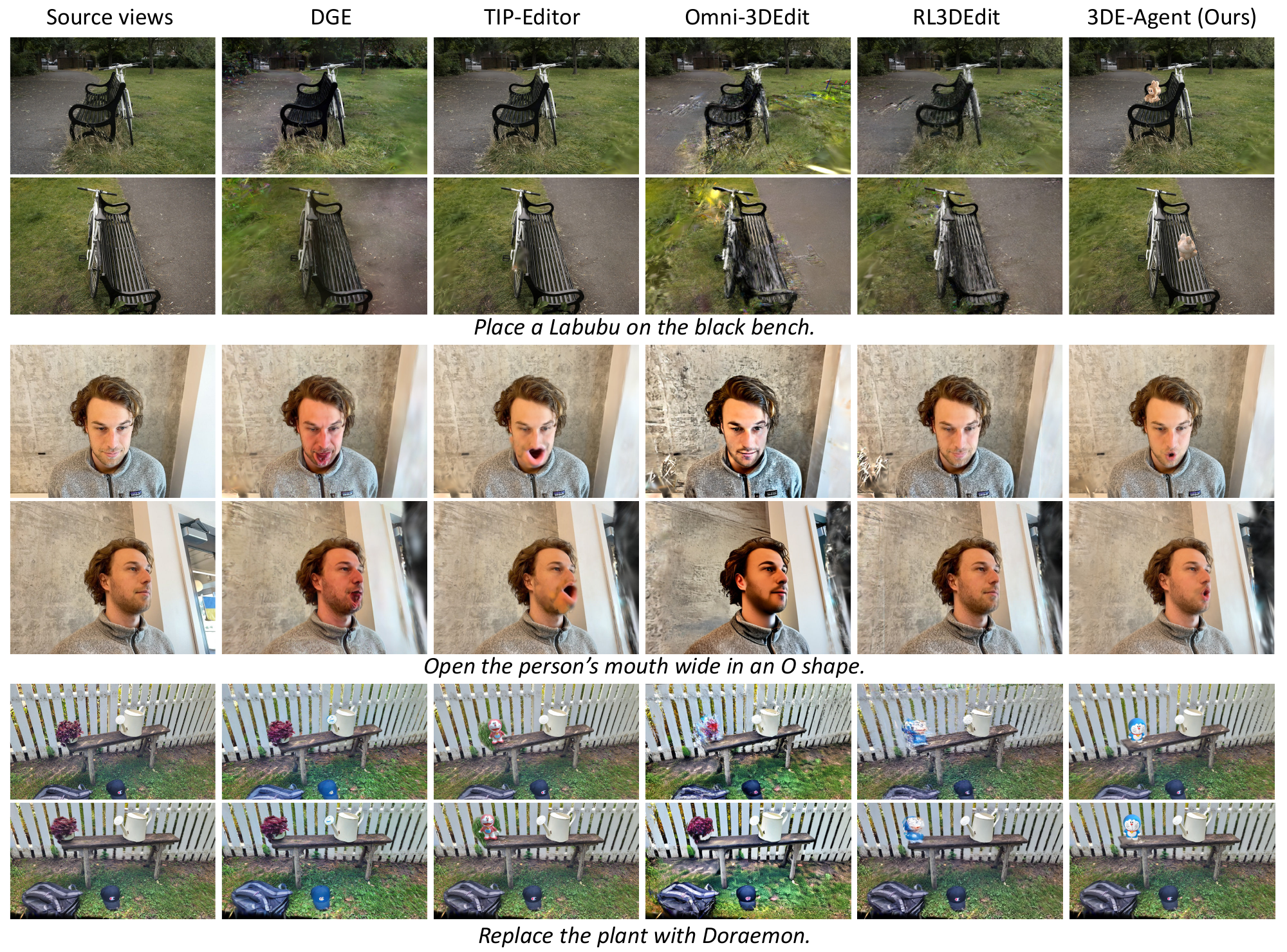}
\caption{\textbf{Qualitative comparisons.} 3DE-Agent successfully accomplishes object addition, deformation, and composition instructions with better visual quality than previous methods.}
\label{fig:compare_previous}
\end{figure}

\noindent\textbf{Qualitative Comparison.}
Fig.~\ref{fig:compare_previous} compares editing results with previous methods.
For object addition and deformation, 3DE-Agent produces consistent results under large viewpoint changes, while previous methods may introduce artifacts or fail to complete the edit. For the instruction \textit{``Replace the plant with Doraemon''}, TIP-Editor~\citep{tipeditor} leaves holes after removing the plant. Omni-3DEdit~\citep{omni3dedit} and RL3DEdit~\citep{rl3dedit} exhibit semantic ambiguity and multi-view inconsistency, respectively. 3DE-Agent composes tools to perform the replacement and produces a cleaner result.

\begin{figure}[htbp]
    \centering
    \includegraphics[width=\linewidth]{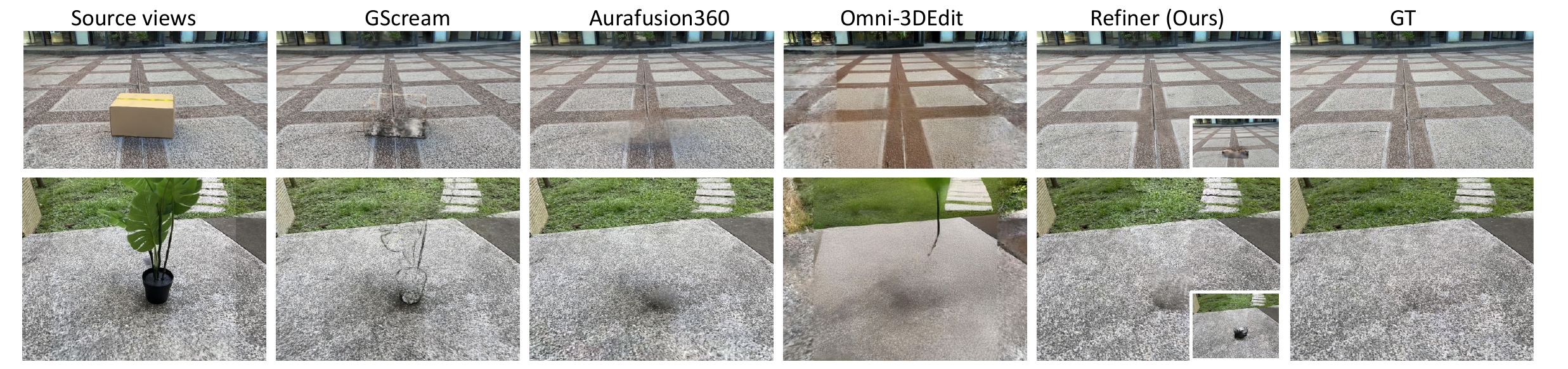}
    \caption{\textbf{Qualitative results on 360-USID benchmark.} The bottom-right image is the Refiner input, which is obtained by employing 3DE-Agent first to remove foreground Gaussians. Refiner outperforms other methods with fine-grained details.}
    \label{fig:quan_360usid}
\end{figure}

\noindent\textbf{Refiner Comparison on 3D Removal.}
To study the performance of Refiner, we compare it with previous methods focusing on 3D removal on 360-USID benchmark.
Tab.~\ref{tab:quantitative_comparison} reports the quantitative results across seven scenes. Our Refiner achieves the best average PSNR and LPIPS.
Fig.~\ref{fig:quan_360usid} presents the visual comparisons. One can observe that GScream~\citep{gscream} fails to fully remove object Gaussians, Aurafusion360~\citep{aurafusion} and Omni-3DEdit~\citep{omni3dedit} suffer from blur and appearance drift, respectively. In comparison, 3DE-Agent first removes foreground and retains hole artifacts, which are then repaired by Refiner with fine-grained details.

\begin{table}[htbp]
    \centering
    \caption{\textbf{Quantitative comparison (PSNR $\uparrow$ / LPIPS $\downarrow$) on 360-USID benchmark.} Our Refiner achieves the best overall performance.}
    \label{tab:quantitative_comparison}
    \resizebox{\linewidth}{!}{%
    \begin{tabular}{l | ccccccc|c}
        \toprule
        Methods & Carton & Cone & Cookie & Newcone & Plant & Skateboard & Sunflower & Average \\
        \midrule
        SPIn-NeRF~\citep{spinnerf}
        & 16.66 / 0.539
        & 15.44 / 0.389
        & 11.88 / 0.521
        & 17.13 / 0.519
        & 16.85 / 0.401
        & 15.65 / 0.675
        & 23.54 / 0.206
        & 16.73 / 0.464 \\

        LeftRefill~\citep{leftrefill}
        & 14.67 / 0.560
        & 14.93 / 0.380
        & 11.15 / 0.519
        & 16.26 / 0.448
        & 16.18 / 0.463
        & 14.91 / 0.572
        & 18.85 / 0.331
        & 15.28 / 0.468 \\

        Gaussian Grouping~\citep{gsgroup}
        & 16.70 / 0.502
        & 14.55 / 0.366
        & 11.56 / 0.731
        & 16.75 / 0.533
        & 16.18 / 0.440
        & 16.00 / 0.577
        & 20.79 / 0.209
        & 16.07 / 0.480 \\

        GScream~\citep{gscream}
        & 14.69 / 0.587
        & 14.66 / 0.476
        & 12.73 / 0.429
        & 13.66 / 0.605
        & 16.24 / 0.437
        & 12.94 / 0.626
        & 18.47 / 0.436
        & 14.76 / 0.514 \\

        Infusion~\citep{infusion}
        & 14.19 / 0.555
        & 14.16 / 0.439
        & 12.05 / 0.486
        & 9.56 / 0.624
        & 16.13 / 0.406
        & 13.62 / 0.638
        & 21.20 / 0.238
        & 14.42 / 0.484 \\

        AuraFusion360~\citep{aurafusion}
        & 17.68 / 0.473
        & 15.63 / 0.332
        & 12.84 / 0.434
        & 17.54 / 0.426
        & 18.00 / \textbf{0.322}
        & \textbf{17.01} / 0.559
        & \textbf{24.94} / \textbf{0.173}
        & 17.66 / 0.388 \\

        Omni-3DEdit~\citep{omni3dedit}
        & \textbf{18.58} / \textbf{0.452}
        & 16.30 / 0.360
        & 13.18 / 0.465
        & 17.83 / 0.336
        & 17.60 / 0.411
        & 16.76 / 0.521
        & 23.80 / 0.224
        & 17.72 / 0.395 \\
        \midrule

        \textbf{Refiner (Ours)}
        & 18.29 / 0.489
        & \textbf{16.73} / \textbf{0.250}
        & \textbf{13.58} / \textbf{0.313}
        & \textbf{18.03} / \textbf{0.302}
        & \textbf{18.34} / 0.406
        & 16.77 / \textbf{0.503}
        & 23.42 / 0.201
        & \textbf{17.88} / \textbf{0.352} \\
        \bottomrule
    \end{tabular}%
    }
\end{table}

\begin{figure}[htbp]
    \centering
    \includegraphics[width=0.75\linewidth]{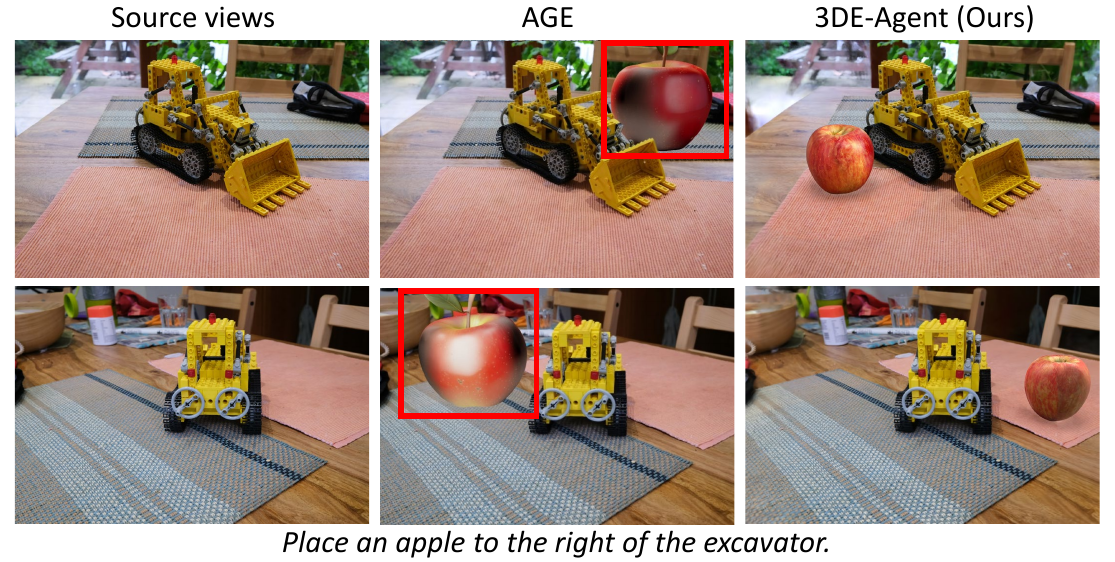}
    \caption{\textbf{Comparison with AGE.} 3DE-Agent achieves better visual results and correct placement.}
    \label{fig:age_comparison}
\end{figure}

\noindent\textbf{Comparison with AGE.}
We further compare 3DE-Agent with the concurrent work AGE~\citep{age}, which employs a multi-agent framework to use multimodal models as tools without self-improvement.
Since AGE has not released its code, we follow the editing instruction reported in its paper and present the qualitative comparison in Fig.~\ref{fig:age_comparison}.
AGE relies on vanilla TRELLIS for object generation and lacks a mechanism to correct errors introduced during editing, resulting in a plastic-like apple at an incorrect position.
In contrast, 3DE-Agent produces photorealistic apples and places them to the right of the excavator.

\subsection{Diagnostic Studies}
\label{sec:diagnostic}

\noindent\textbf{Ablation Studies.}
In Tab.~\ref{tab:ablation}, we ablate the two components by using the initial tools directly for 3DE-Agent editing and removing the Refiner, respectively.
Without Tool Evolution, the initial tools are not sufficiently adapted to the functional requirements of 3D editing, leading to inaccurate object localization, appearance drift, and incorrect spatial composition.
Without the Refiner, 3DE-Agent relies on 2D editing or inpainting models to mitigate artifacts, but these models cannot effectively repair them across views, resulting in suboptimal performance.
Please refer to the \textbf{Supplementary Material} for more ablation results and visualizations.

\begin{table}[htbp]
\centering
\caption{\textbf{Ablation studies of 3DE-Agent.} C, D, and V denote CLIP-D, DeQA, and Claude Opus scores, respectively.}
\label{tab:ablation}
\small
\setlength{\tabcolsep}{6pt}
\renewcommand{\arraystretch}{1.15}
\begin{tabular}{@{}l|ccc|ccc@{}}
\toprule
& \multicolumn{3}{c|}{\textbf{Simple}}
& \multicolumn{3}{c}{\textbf{Complex}} \\
\cmidrule(lr){2-4} \cmidrule(lr){5-7}
Method & C & D & V & C & D & V \\
\midrule
\textbf{3DE-Agent}
& \textbf{0.136} & \textbf{3.454} & \textbf{3.49} & \textbf{0.106} & \textbf{3.509} & \textbf{4.11} \\
w/o Tool Evolution
& 0.118 & 3.312 & 2.89 & 0.086 & 3.246 & 3.34 \\
w/o Refiner
& 0.132 & 3.393 & 3.21 & 0.095 & 3.378 & 3.91 \\
\bottomrule
\end{tabular}
\end{table}

\begin{figure}[htbp]
    \centering
    \includegraphics[width=\linewidth]{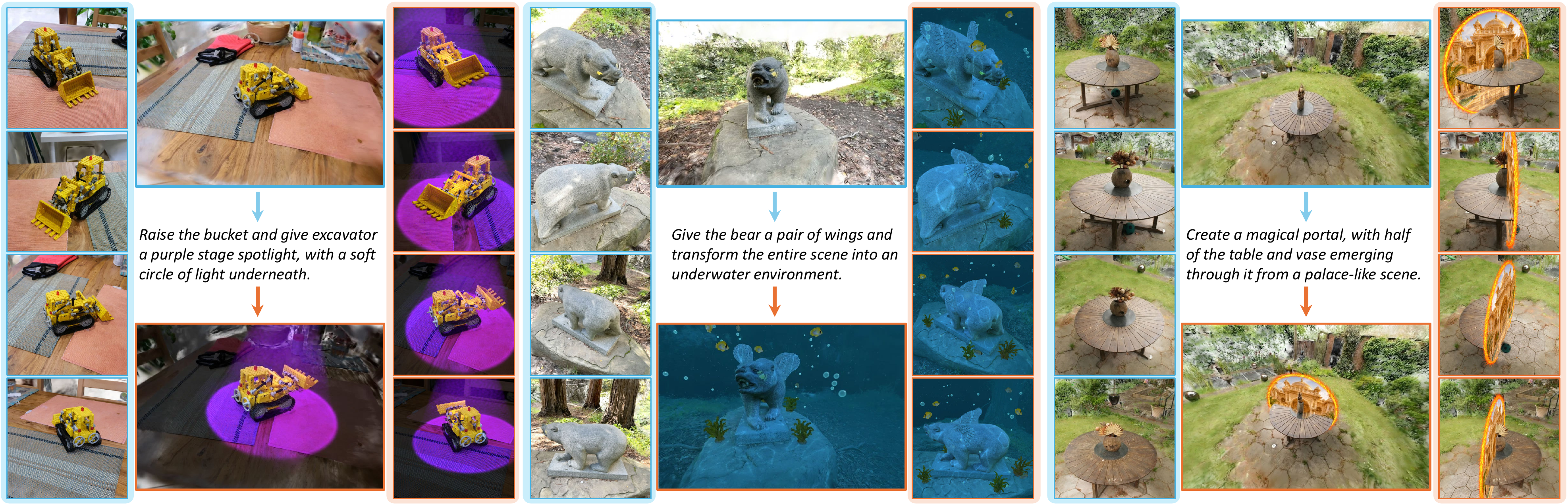}
    \caption{\textbf{Generalization to more challenging editing instructions.} Given diverse instructions, 3DE-Agent selects and composes tools to manipulate objects and transform scenes. The examples show source and edited Gaussians from multiple viewpoints.}
    \label{fig:applications}
\end{figure}

\noindent\textbf{Functional Tool Composition.}
By composing the improved functional tools, 3DE-Agent can produce promising and impressive editing.
As shown in Fig.~\ref{fig:applications}, in the first example, 3DE-Agent raises the excavator bucket and simulates a purple spotlight by adjusting the opacity of Gaussians within the light beam, creating the appearance of light scattering in the air.
To transform the bear scene into an underwater environment, it adds and arranges aquatic plants, fish, and bubbles, while also simulating underwater light reflections on the bear.
For the third instruction, 3DE-Agent accurately removes half of the table and aligns the placed portal with the remaining table and vase, making them appear to emerge from a palace-like scene into the garden.

\begin{figure}[htbp]
    \centering
    \includegraphics[width=0.95\linewidth]{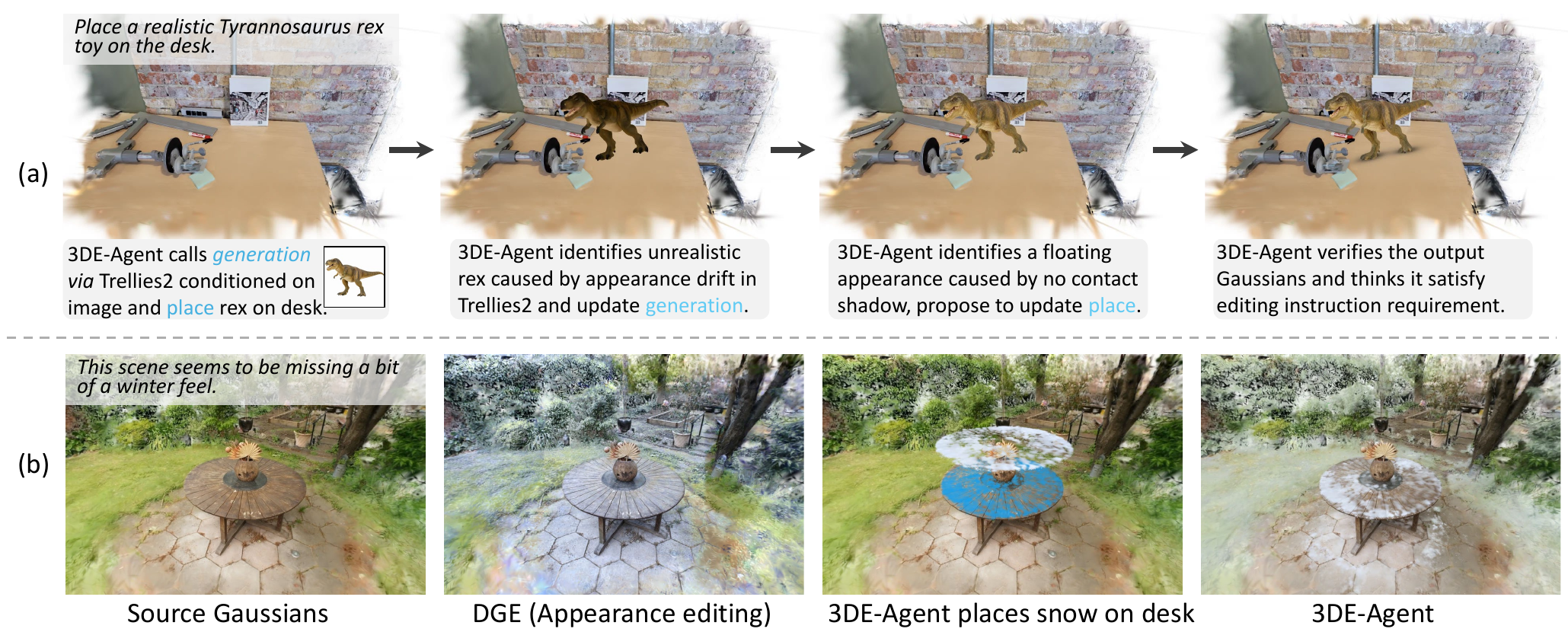}
    \caption{\textbf{Analysis of 3DE-Agent during training and inference.} (a) During the 3DE-Agent training stage, it diagnoses an appearance mismatch and a floating appearance in successive edits, then improves the generation and placement tools. (b) With a given instruction to make the garden in winter, previous methods like DGE only modify appearance, while 3DE-Agent places snow on the desk.}
    \label{fig:train_inference}
\end{figure}

\noindent\textbf{Edit--Diagnose--Evolve Analysis.}
We use an example in Fig.~\ref{fig:train_inference}(a) to illustrate how 3DE-Agent leverages the VLM's strong diagnostic capabilities for self-improvement.
When placing a rex toy on a desk, 3DE-Agent traces the unrealistic appearance to color drift in TRELLIS.2~\citep{trellis2} and adds color adjustment to the generation tool.
After re-editing, it attributes the toy's floating appearance to the absence of a contact shadow and updates the placement tool accordingly.
This ability to identify the most critical issue in the current result and progressively improve tools is essential to the self-improvement of 3DE-Agent.

\noindent\textbf{Creative Editing.}
We observe that, without task-specific priors such as predefined workflows, 3DE-Agent can explore creative ways to accomplish editing tasks.
As shown in Fig.~\ref{fig:train_inference}(b), to transform the garden into a winter scene, previous methods~\citep{dge,gaussianeditor,omni3dedit} like DGE rely on appearance editing to modify the scene's appearance.
3DE-Agent instead estimates the table's support plane and places nonuniformly distributed snow on it, introducing explicit snow geometry to create a more realistic winter effect. Additional multi-view rendering videos are available at \url{https://mt-cly.github.io/3DE-Agent_project_page/}.

%% file: chapter/5_conclusion_limitation.tex
\section{Conclusion}
In this paper, we presented \textbf{3DE-Agent}, a self-improving agent for instruction-driven 3D scene editing. Given an editing instruction, 3DE-Agent selected and composed tools to perform the requested edit. Through \textit{Feedback-Driven Tool Evolution}, it learned from execution experience to improve its tool library across editing tasks. We further introduced \textit{Data-Driven Refiner Learning}, which trained a multi-view \textit{Refiner} on agent-generated data to repair artifacts introduced by editing operations. Experiments on diverse 3D editing instructions and the 360-USID benchmark demonstrated the effectiveness of 3DE-Agent in task completion and visual quality. Beyond creative content creation, universal instruction-driven 3D scene editing also provides a scalable scene-customization and data-augmentation engine for embodied AI simulation~\citep{marketgen}, world action modeling~\citep{oswam}, and autonomous driving perception~\citep{bevdilation}.

\noindent\textbf{Limitation.}
3DE-Agent has two limitations. First, its reliance on a proprietary VLM limits fully local deployment. Second, although self-improvement in 3DE-Agent helps to bridge the functional gap between vanilla multimodal models and the 3D editing tools, the agent's capabilities remain dependent on its underlying models and tools. We believe that more capable 3D native models and tools could further improve 3DE-Agent performance.

%% file: chapter/6_appendix.tex
This appendix provides additional implementation details, experimental protocols, ablation studies, and qualitative analyses for \textbf{3DE-Agent}:
\begin{itemize}
    \item \textbf{Section~\ref{sec:supp_tool_evolution}}: Feedback-Driven Tool Evolution details (harness prompts, consolidated experience, tool evolution trajectory, and representative evolved tools).
    \item \textbf{Section~\ref{sec:supp_refiner}}: Data-Driven Refiner Learning details (agentic pseudo-paired data curation, student trajectory drift analysis, and hybrid-policy self-distillation pseudocode).
    \item \textbf{Section~\ref{sec:supp_benchmark}}: Benchmark, baselines, and evaluation protocol (full training/test instruction lists, VLM evaluation protocol, and baseline evaluation setup).
    \item \textbf{Section~\ref{sec:supp_ablations}}: Additional ablation studies (Tool Evolution design choices, Refiner sampling policy, and the effect of different VLM backbones).
    \item \textbf{Section~\ref{sec:supp_qualitative}}: Failure case analysis, a \textit{Plan--Execute--Verify} loop case study, and additional multi-view qualitative results.
\end{itemize}

\section{Feedback-Driven Tool Evolution}
\label{sec:supp_tool_evolution}

\subsection{Harness Prompts and Experience}
\label{sec:supp_dual_harness}
As introduced in the main paper, 3DE-Agent uses two harnesses driven by the same VLM within a single continuous conversation, allowing the model to inspect its own editing history directly during diagnosis.

\begin{figure}[t]
    \centering
    \includegraphics[width=\linewidth,height=0.44\textheight,keepaspectratio]{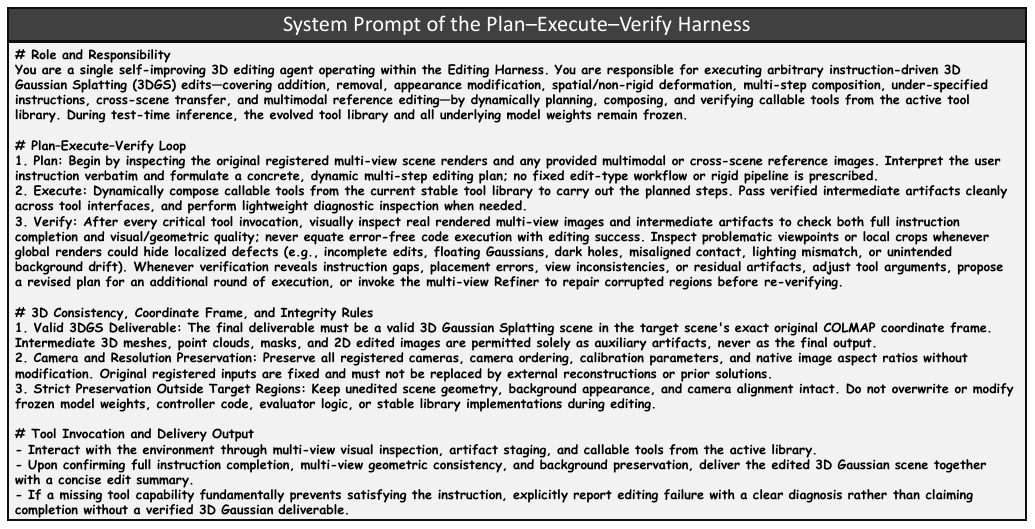}
    \caption{\textbf{System prompt of the \textit{Plan--Execute--Verify} harness.} Guides dynamic multi-step 3DGS editing, visual verification, and 3D consistency during both training and inference.}
    \label{fig:supp_editing_prompt}
\end{figure}

The first harness guides 3DE-Agent during \textit{Edit}, with its system prompt shown in Fig.~\ref{fig:supp_editing_prompt}. It instructs the agent to follow the instruction faithfully, compose tools under the \textit{Plan--Execute--Verify} loop, inspect multi-view renders, and output a valid 3D Gaussian scene in the original COLMAP frame with all cameras and aspect ratios preserved.

\begin{figure}[t]
    \centering
    \includegraphics[width=\linewidth,height=0.44\textheight,keepaspectratio]{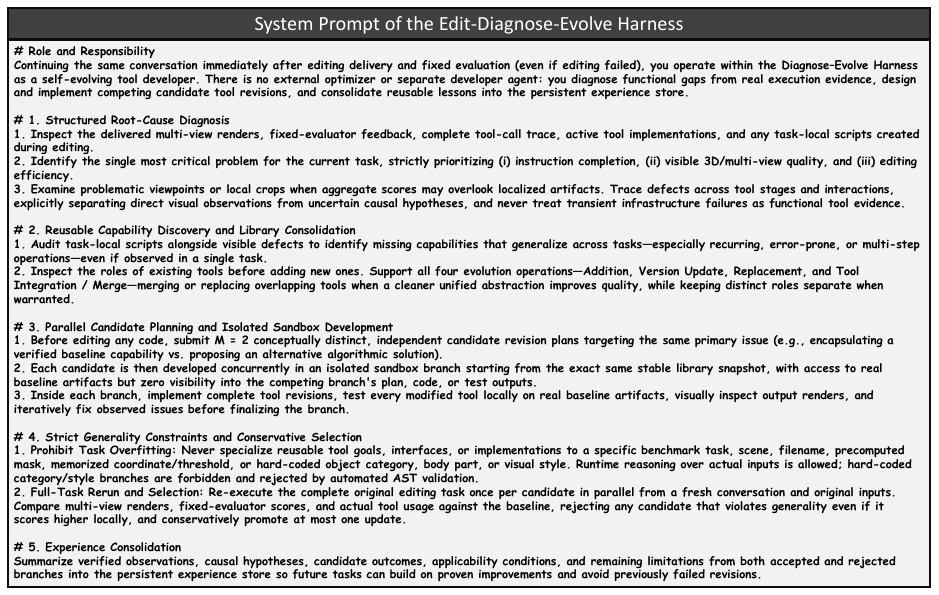}
    \caption{\textbf{System prompt of the \textit{Edit--Diagnose--Evolve} harness.} Guides root-cause diagnosis, parallel candidate development ($M=2$), generality enforcement, and experience consolidation during training.}
    \label{fig:supp_improve_prompt}
\end{figure}

\begin{figure}[t]
    \centering
    \includegraphics[width=\linewidth,height=0.44\textheight,keepaspectratio]{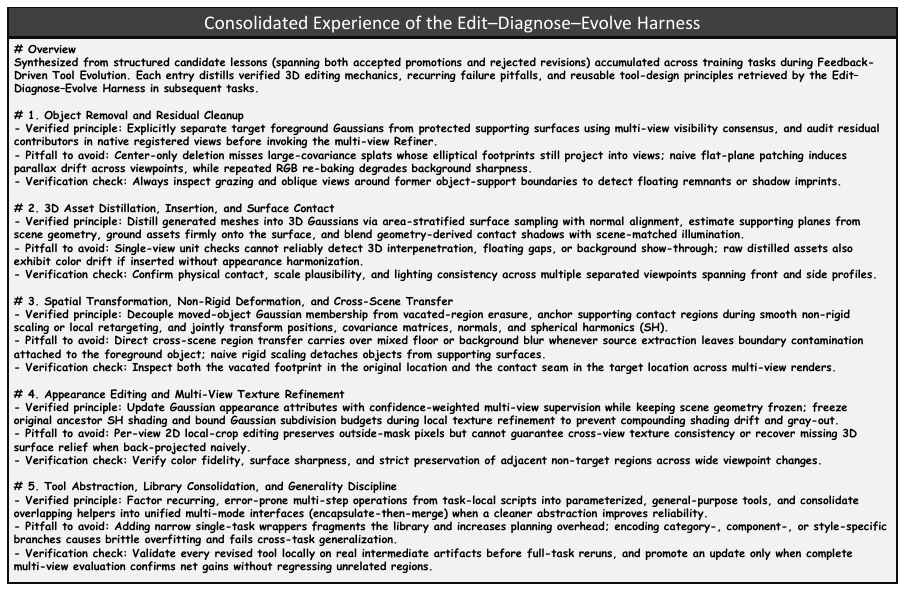}
    \caption{\textbf{Consolidated experience of the \textit{Edit--Diagnose--Evolve} harness.} Key 3D editing principles, pitfalls, and tool-design lessons distilled from accepted and rejected candidate revisions.}
    \label{fig:supp_experience}
\end{figure}

The second harness guides \textit{Diagnose} and \textit{Evolve} during training, continuing the same conversation right after delivery and evaluation, as shown in Fig.~\ref{fig:supp_improve_prompt}. It asks the agent to pinpoint one primary issue from execution logs and multi-view renders, draft $M=2$ independent revision plans, test each candidate in an isolated sandbox under generality constraints, and keep at most one update after parallel reruns. Lessons from both accepted and rejected candidates are consolidated into reusable experience, as summarized in Fig.~\ref{fig:supp_experience}.

The consolidated experience in Fig.~\ref{fig:supp_experience} is not a collection of instance-specific tricks. Rather, it captures recurring lessons from past failures---such as avoiding inconsistent per-view edits, preserving scene scale and coordinates, restricting changes to target regions, and checking multi-view renders---which guide the direction of subsequent self-improvement iterations.

\subsection{Tool Evolution Trajectory}
\label{sec:supp_evolution_trajectory}
\label{sec:supp_tool}
\begin{figure}[t]
    \centering
    \includegraphics[width=\linewidth,height=0.50\textheight,keepaspectratio]{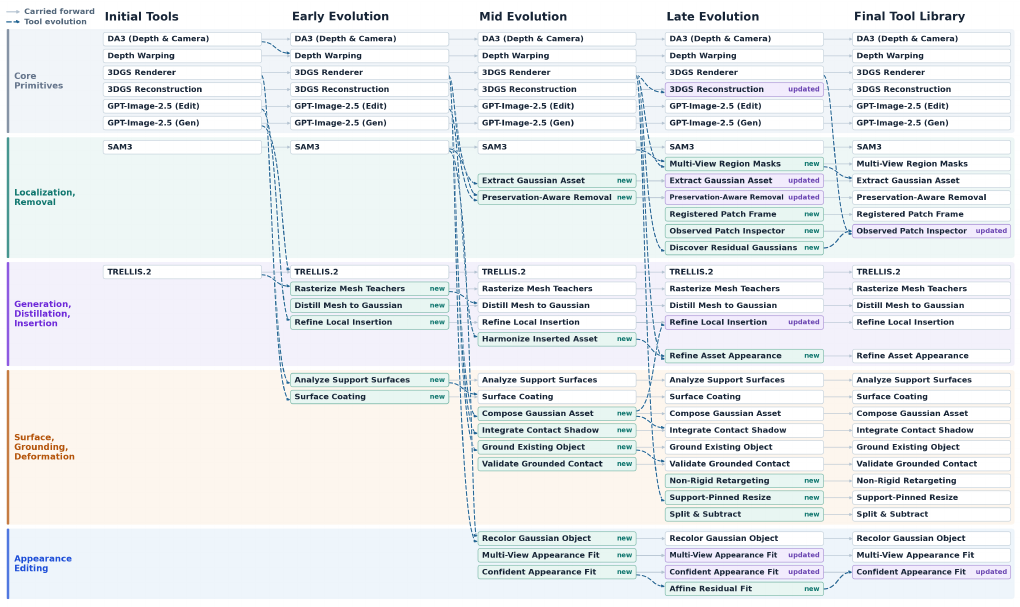}
    \caption{\textbf{Overview of Feedback-Driven Tool Evolution in 3DE-Agent.} Starting from raw off-the-shelf models (\textit{DA3}, \textit{SAM3}, \textit{TRELLIS.2}, \textit{GPT-Image-2.5}) and basic 3DGS primitives, 3DE-Agent evolves specialized 3D editing tools across training stages. Solid gray links show carried-forward tools; dashed blue curves show tool evolution and composition.}
    \label{fig:tool_evolution}
\end{figure}

During SI, we allow 3DE-Agent to freely reorganize its tool library: wrapping recurring workflows into new tools, refining existing ones, replacing earlier designs, or merging overlapping helpers into unified interfaces. As illustrated in Fig.~\ref{fig:tool_evolution}, the library grows from raw model wrappers and basic 3DGS primitives into a compact, composable toolset as training progresses, keeping the interface clean for multi-step planning.

To illustrate how the tool library evolves, we list six representative capabilities and visualize their evolution in Fig.~\ref{fig:tool_evolution}.

\noindent\textbf{Multi-View Object Localization.}
Running raw SAM3~\citep{sam3} independently per view often yields inconsistent 2D masks and gives no direct link to 3D Gaussians. Instead of semantic-feature training (as in Gaussian Grouping~\citep{gaussian_grouping}), SI evolves a concurrent multi-view localization pipeline that queries SAM3 across registered cameras and aggregates cross-view visibility to select source 3D Gaussians directly. Given view masks or a short text prompt, the tool outputs a verified 3D selection and visual diagnostics that downstream extraction, grounding, recoloring, and removal tools directly reuse.

\noindent\textbf{Preservation-Aware Removal and Residual Attribution.}
Without a dedicated removal tool, naive deletion either erodes background geometry or leaves floating Gaussians. Through SI, the agent adds protected-region constraints and follows a two-step pattern: it first builds a standalone helper to locate Gaussians behind residual artifacts, then merges it into the main patch-inspection tool as an option. The final removal tool enforces boundary and protected-region checks before auditing residuals and invoking the Refiner.

\noindent\textbf{Asset Distillation and Appearance Harmonization.}
Raw TRELLIS.2~\citep{trellis2} outputs textured meshes that often show color drift and lighting mismatch in real 3DGS scenes. SI first builds a multi-view mesh-to-Gaussian distillation step and an early harmonizer, then replaces the harmonizer with a redesigned appearance refiner while updating local insertion refinement to optimize geometry as well. Generated meshes are rasterized into multi-view targets, distilled into 3D Gaussians, and harmonized with scene lighting and local boundaries.

\noindent\textbf{Surface Analysis, Grounding, and Contact Integration.}
Without explicit spatial-support tools, inserted or transferred objects often float or tilt relative to supporting surfaces. Across placement tasks, SI incrementally adds supporting-plane estimation, object grounding, multi-view contact checks, and contact-shadow blending. The same surface-analysis tool also supports geometry-aware surface coating.

\noindent\textbf{Confident Multi-View Appearance Fitting.}
Naive per-view 2D editing often causes blurry or view-inconsistent textures once projected back to 3D Gaussians. SI initially builds separate fitters for affine material shifts and residual transport, then merges them into one multi-mode interface. The unified fitter updates Gaussian appearance under confidence-weighted multi-view supervision while keeping geometry frozen.

\noindent\textbf{Non-Rigid Deformation and Local Retargeting.}
Because the initial library lacks 3D deformation tools, rigid scaling or per-view 2D editing often detaches objects from supports or breaks 3D consistency. SI evolves explicit Gaussian geometry tools for local retargeting, support-pinned smooth scaling, and fine-grained Gaussian splitting. For continuous deformations, the agent applies support-pinned scaling and local retargeting with contact regions anchored. For large semantic edits (such as facial expressions or limb motion), it composes these tools with single-view editing (\textit{GPT-Image-2.5}~\citep{gptimage25}), monocular depth estimation (\textit{DA3}~\citep{da3}), and depth warping to keep views consistent.

\section{Data-Driven Refiner Learning}
\label{sec:supp_refiner}
\label{sec:supp_implementation_details}

\subsection{Pseudo-Paired Data Curation}
\label{sec:supp_data_curation}

\begin{figure}[t]
    \centering
    \includegraphics[width=\linewidth]{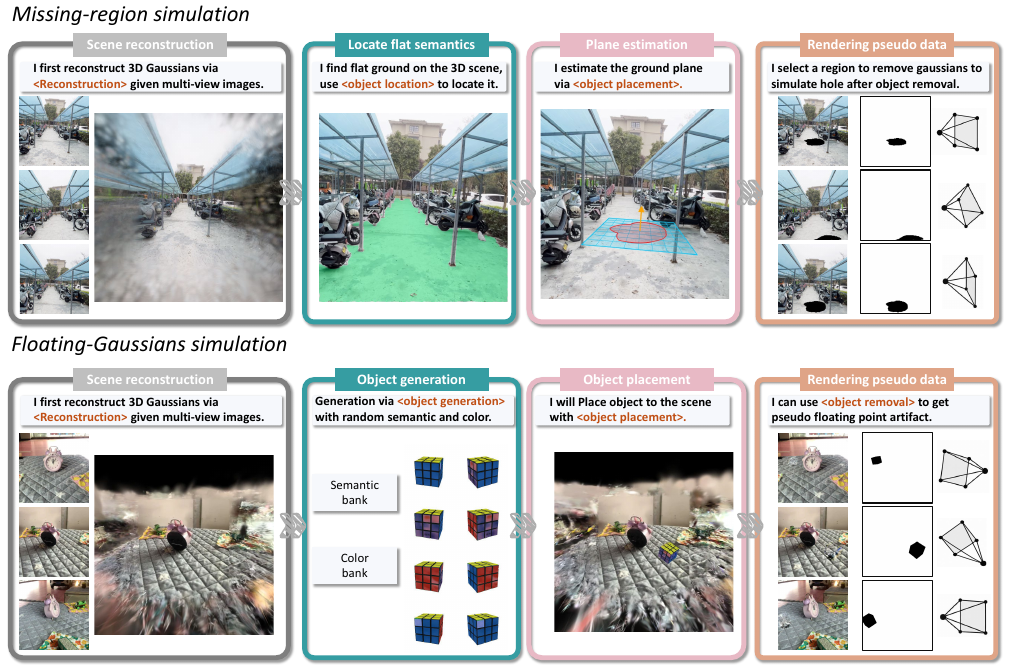}
    \caption{\textbf{Data curation pipeline.} We leverage 3DE-Agent to simulate two types of artifacts, including missing-regions and floating-Gaussians.}
    \label{fig:data_pipeline}
\end{figure}

We elaborate on the training data construction for the Refiner.
In practice, the artifacts introduced by 3DE-Agent during tool invocation fall mainly into two categories: \textit{missing-regions} exposed after object removal and \textit{floating-Gaussians} left behind by Gaussian transformations.
To match the artifact distribution encountered at inference, we design two data curation pipelines executed directly by 3DE-Agent on existing 3D scenes, as shown in Fig.~\ref{fig:data_pipeline}.

For \textit{missing-region simulation}, 3DE-Agent first identifies approximately planar semantic regions in the scene, such as walls or the ground.
3DE-Agent then selects a randomly shaped local region and removes the Gaussians within it to mimic view-consistent holes exposed after object removal, while the original scene provides exact multi-view ground truth.

For \textit{floating-Gaussians simulation}, we maintain a semantic bank containing 100 object categories and a color bank containing 25 color variants.
3DE-Agent randomly samples an object category and color, generates a corresponding 3D object, and places it into the scene.
3DE-Agent then removes the inserted object using \textit{object removal}.
The incompletely removed Gaussians naturally exhibit floating-Gaussian artifact patterns, providing realistic corrupted training observations for the Refiner without manual annotation.

\subsection{Hybrid-Policy Self-Distillation}
\label{sec:supp_hybrid_opsd}

\begin{figure}[t]
    \centering
    \includegraphics[width=0.68\linewidth]{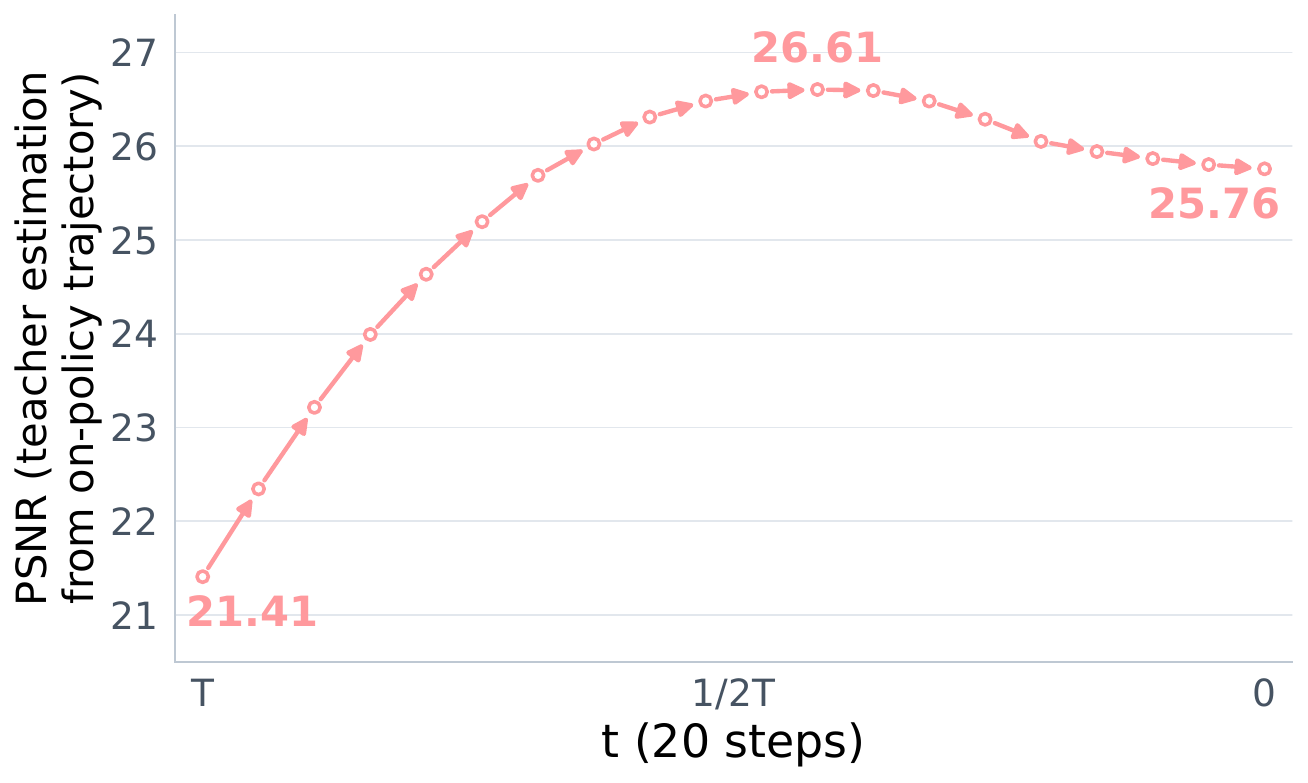}
    \caption{\textbf{Student trajectory drift.}
    The teacher output quality decreases after $\frac{1}{2}T$ along the student trajectory.}
    \label{fig:teacher_psnr}
\end{figure}

To obtain noisy multi-view latent $\hat z_t$ at timestep $t\in\{1,\ldots,T\}$, the student model performs on-policy rollout ($i.e.$, sampling) starting from $z_T^{\mathrm{on}}$ via Euler updates~\citep{edm}:
\begin{equation}
    z^{\mathrm{on}}_T
    =
    \sigma_T \epsilon,
    \qquad
    \epsilon\sim\mathcal{N}(0,\mathbf{I}),
\end{equation}
\begin{equation}
    z_{t-1}^{\mathrm{on}}
    =
    z_t^{\mathrm{on}}
    +
    \Delta\sigma_t
    \frac{
        z_t^{\mathrm{on}}
        -
        f_S(z_t^{\mathrm{on}},t;c_S)
    }{\sigma_t},
    \label{eq:student_rollout}
\end{equation}
where $\epsilon$ is Gaussian noise, $\sigma_t$ is the noise level, and $\Delta\sigma_t=\sigma_{t-1}-\sigma_t$.
We collect noisy latent $\hat z_t$ along the sampling trajectory after stop-gradient with $\hat z_t=\operatorname{sg}(z_t^{\mathrm{on}})$.

Although on-policy sampling enables supervision on states actually visited by the student, accumulated rollout errors progressively induce a distribution shift from the teacher, degrading the quality of teacher supervision~\citep{earlystop}.
Numerically, we perform a pilot study by randomly sampling 500 training examples and collecting their student on-policy trajectories $\hat z_t$.
The average PSNR of the teacher prediction $f_T(\hat z_t,t;c_T)$ with respect to the clean target is reported in Fig.~\ref{fig:teacher_psnr}.
The teacher prediction quality initially improves as denoising proceeds, but starts to decrease after approximately $\frac{1}{2}T$, indicating degraded teacher supervision along long student rollouts.

We therefore adopt the hybrid-policy sampling strategy introduced in the main paper, which retains on-policy states in the early, high-noise steps ($\frac{1}{2}T < t \le T$) and uses standard diffusion forward noising from the VAE-encoded~\citep{sd} ground-truth latent $z_{\mathrm{gt}}$ in the later, low-noise steps ($1 \le t \le \frac{1}{2}T$).
This hybrid-policy sampling strategy mitigates student trajectory drift in low-noise detail refinement while retaining on-policy training at high noise levels.

\begin{algorithm}[ht!]
\caption{Refiner Training via Hybrid-Policy Self-Distillation}
\label{alg:hybrid_opsd}
\begin{algorithmic}[1]

\REQUIRE
Student $f_S$, frozen teacher $f_T$,
training pair $(\mathcal{I}_{\mathrm{pseudo}},
\mathcal{I}_{\mathrm{gt}},\mathcal{P},\mathcal{M})$,
noise schedule $\{\sigma_t\}_{t=1}^{T}$,
CFG scale $w$

\STATE Construct conditions
$c_S=(\mathcal{I}_{\mathrm{pseudo}},I_{\mathrm{gt}}^0,
\mathcal{P},\mathcal{M})$
and
$c_T=(\mathcal{I}_{\mathrm{gt}},I_{\mathrm{gt}}^0,
\mathcal{P},\mathcal{M})$

\STATE Encode $\mathcal{I}_{\mathrm{gt}}$
to obtain clean latent $z_{\mathrm{gt}}$

\STATE Sample timestep $t\sim\mathcal{U}\{1,\ldots,T\}$

\IF{$t>\frac{1}{2}T$}
    \STATE Sample $\epsilon\sim\mathcal{N}(0,\mathbf{I})$
    \STATE $z_T^{\mathrm{on}}\leftarrow\sigma_T\epsilon$

    \FOR{$k=T,T-1,\ldots,t+1$}
        \STATE $\hat z_{0,S}\leftarrow
        f_S(z_k^{\mathrm{on}},k;c_S)$

        \STATE $z_{k-1}^{\mathrm{on}}\leftarrow
        z_k^{\mathrm{on}}
        +(\sigma_{k-1}-\sigma_k)
        \frac{z_k^{\mathrm{on}}-\hat z_{0,S}}
        {\sigma_k}$
    \ENDFOR

    \STATE $\hat z_t\leftarrow
    \operatorname{sg}(z_t^{\mathrm{on}})$
\ELSE
    \STATE Sample $\epsilon\sim\mathcal{N}(0,\mathbf{I})$
    \STATE $\hat z_t\leftarrow
    z_{\mathrm{gt}}+\sigma_t\epsilon$
\ENDIF

\STATE $\hat z_{0,S}\leftarrow
f_S(\hat z_t,t;c_S)$

\STATE $\hat z_{0,T}^{\mathrm{cond}}\leftarrow
f_T(\hat z_t,t;c_T)$

\STATE $\hat z_{0,T}^{\mathrm{uncond}}\leftarrow
f_T(\hat z_t,t;c_{\emptyset})$

\STATE $\hat z_{0,T}^{\mathrm{cfg}}\leftarrow
\hat z_{0,T}^{\mathrm{uncond}}
+w\left(
\hat z_{0,T}^{\mathrm{cond}}
-\hat z_{0,T}^{\mathrm{uncond}}
\right)$

\STATE $\mathcal{L}_{\mathrm{OPSD}}\leftarrow
\frac{1}{\sigma_t^2}
\left\|
\hat z_{0,S}
-\operatorname{sg}(\hat z_{0,T}^{\mathrm{cfg}})
\right\|_2^2$

\STATE Update $f_S$ using
$\nabla\mathcal{L}_{\mathrm{OPSD}}$

\end{algorithmic}
\end{algorithm}

\noindent\textbf{Pseudocode of Refiner Training.}
Alg.~\ref{alg:hybrid_opsd} details Refiner training with hybrid-policy sampling. Classifier-free guidance (CFG) is applied \emph{only} to the frozen teacher $f_T$ when forming the target $\hat z_{0,T}^{\mathrm{cfg}}$, while the student $f_S$ takes only the conditional input $c_S$ during both training and inference. The distilled Refiner therefore needs only a single conditional forward pass per denoising step at test time.

\section{Benchmark and Evaluation Protocol}
\label{sec:supp_benchmark}
\label{sec:supp_data_pipeline}

\subsection{Benchmark and Instruction Lists}
\label{sec:supp_benchmark_lists}

We provide the detailed benchmark composition in Tabs.~\ref{tab:training_instructions} and~\ref{tab:test_instructions}. Instead of collecting new scenes from scratch, we integrate publicly available 3D scene datasets, including CO3D~\citep{co3d}, Mip-NeRF 360~\citep{mipnerf360}, SPIn-NeRF~\citep{spinnerf}, Instruct-NeRF2NeRF~\citep{instructn2n}, and LERF~\citep{lerf}, covering tabletop, indoor, outdoor, and portrait scenes. For each task category, we design task-specific prompts covering both simple atomic instructions and complex instructions. There is no overlap between the training and test editing instructions. The scene and editing instruction associated with each training and test sample are reported in the tables.

\begin{table}[t]
\centering
\caption{\textbf{Editing instructions in our training set.}}
\label{tab:training_instructions}
\small
\setlength{\tabcolsep}{5pt}
\renewcommand{\arraystretch}{1.16}
\begin{tabularx}{\linewidth}{
    @{}l
    >{\raggedright\arraybackslash}p{2.5cm}
    >{\raggedright\arraybackslash}X@{}
}
\toprule
Type & Scene & Editing instruction \\
\midrule

\multirow[t]{4}{*}{Add}
& Bonsai & Add a small ceramic lantern beside the bonsai pot. \\
& Book & Place a realistic Tyrannosaurus rex toy on the desk. \\
& Backpack & Hang a small keychain on the backpack. \\
& Chair & Put a soft cushion on the chair seat. \\
\midrule

\multirow[t]{4}{*}{Remove}
& Counter & Take the oven mitt off the countertop. \\
& Bonsai & Erase the small object sitting beside the bonsai pot. \\
& Toytruck & Clear the toy truck from the pavement. \\
& Figurines & Remove the yellow long-legged toy from the table. \\
\midrule

\multirow[t]{4}{*}{Appearance}
& Bonsai & Recolor the bonsai pot into a matte blue ceramic finish. \\
& Flowers & Turn the flower petals bright golden yellow. \\
& Backpack & Give the backpack a worn leather texture. \\
& Toytruck & Paint the toy truck body with red-and-white stripes. \\
\midrule

\multirow[t]{4}{*}{Spatial / Deformation}
& Counter & Rotate the jar on the countertop by about 90 degrees. \\
& Donuts & Slide the pink glazed donut closer to the edge of the box. \\
& Teddybear & Lift the teddy bear's right arm upward. \\
& Chair & Extend the backrest of the chair so it stands taller. \\
\midrule

\multirow[t]{4}{*}{Composition}
& Counter & Clear away the paper towel roll and set a red apple on the countertop. \\
& Waldo Kitchen & Swap the toaster for a coffee maker finished in matte black. \\
& Suitcase & Replace the suitcase with a closed wooden crate and put a traffic cone beside it. \\
& Backpack & Restyle the backpack in worn leather and hang a small keychain on it. \\
\midrule

\multirow[t]{4}{*}{Under-specified}
& Camp & Give the campsite a late-autumn mood. \\
& Bonsai & Dress up the bonsai table with a more festive feel. \\
& Suitcase & Prepare the suitcase so it looks ready for an international trip. \\
& Chair & Make the chair look cozier and more inviting. \\
\midrule

\multirow[t]{3}{*}{Cross-scene}
& Bonsai $\rightarrow$ Counter
& Move the bonsai plant from Bonsai onto the kitchen countertop. \\
& Backpack $\rightarrow$ Suitcase
& Bring the backpack over and set it on the ground beside the suitcase. \\
& Mug $\rightarrow$ Chair
& Take the mug from the first scene and place it onto the chair. \\
\midrule

\multirow[t]{3}{*}{Multimodal}
& Bonsai
& Apply the wood texture from the reference image to the bonsai table. \\
& Suitcase
& Match the suitcase's color pattern to the reference image. \\
& Toytruck
& Orient the toy truck to align with the pose shown in the reference image. \\
\bottomrule
\end{tabularx}
\end{table}

\begin{table}[p]
\centering
\caption{\textbf{Editing instructions in our test set.}}
\label{tab:test_instructions}
\small
\setlength{\tabcolsep}{5pt}
\renewcommand{\arraystretch}{1.16}
\begin{tabularx}{\linewidth}{
    @{}l
    >{\raggedright\arraybackslash}p{2.5cm}
    >{\raggedright\arraybackslash}X@{}
}
\toprule
Type & Scene & Editing instruction \\
\midrule

\multirow[t]{6}{*}{Add}
& Kitchen & Place an apple to the right of the excavator. \\
& Garden & Place a Doraemon on the table. \\
& Bear & Give the bear a hat. \\
& Bicycle & Place a Labubu on the black bench. \\
& Face & Give him sunglasses. \\
& Teatime & Place a small yellow rubber duck beside the white mug. \\
\midrule

\multirow[t]{6}{*}{Remove}
& Garden & Remove the vase and all its contents. \\
& Bicycle & Remove the bicycle. \\
& Kitchen & Remove the toy excavator from the table. \\
& Teatime & Remove the red apple from the table. \\
& spinnerf10 & Remove the watering can from the bench. \\
& Bear & Remove the bear stone. \\
\midrule

\multirow[t]{6}{*}{Appearance}
& Face & Turn the person into a clown with clown makeup and a fluffy, curly afro. \\
& Bear & Make the bear black. \\
& Bicycle & Turn it into an autumn scene. \\
& Fangzhou & Turn the person into a plaster statue. \\
& Kitchen & Paint the excavator red while preserving its black tracks. \\
& Garden & Make this garden snowy. \\
\midrule

\multirow[t]{6}{*}{Deform}
& Kitchen & Raise the bucket. \\
& Room & Arrange the shoes neatly. \\
& Face & Open the person's mouth wide in an O shape. \\
& Kitchen & Make the bucket wider. \\
& Person & Raise his left arm. \\
& Bear & Make the bear bigger. \\
\midrule

\multirow[t]{4}{*}{Composition}
& spinnerf10 & Replace the plant with Doraemon. \\
& Garden & Remove the object beneath the vase and transform the scene into Van Gogh painting style. \\
& Kitchen & Place a red apple to the right of the excavator and paint the excavator blue. \\
& Person & Give him a suit, and place a basketball by his feet. \\
\midrule

\multirow[t]{4}{*}{Under-specified}
& Garden & This scene seems to be missing a bit of a winter feel. \\
& Kitchen & How about if the excavator faces on me? \\
& Garden & Move the vase with flowers to the edge of the table. \\
& Teatime & Make the tabletop look tidier. \\
\midrule

\multirow[t]{4}{*}{Cross-scene}
& Kitchen $\rightarrow$ Garden
& Transfer the yellow toy bulldozer to the round wooden table in Garden. \\
& Ramen $\rightarrow$ Teatime
& I want the sheep in the second scene to have the noodle from the first scene. \\
& Stump $\rightarrow$ Garden
& Make the garden in the same season as Stump. \\
& Garden $\rightarrow$ Kitchen
& Transfer the vase with flowers from Garden to the left of the excavator in Kitchen. \\
\midrule

\multirow[t]{4}{*}{Multimodal}
& Person
& Let him be like: \textit{[reference image]}. \\
& Bear
& Make the scene in the style of \textit{[reference image]}. \\
& Kitchen
& Paint the excavator using the colors shown in \textit{[reference image]}. \\
& Face
& Give the person the hairstyle shown in \textit{[reference image]}. \\
\bottomrule
\end{tabularx}
\end{table}

\subsection{VLM-Based Evaluation Protocol}
\label{sec:supp_vlm_eval}

\begin{figure}[t]
    \centering
    \includegraphics[width=\linewidth]{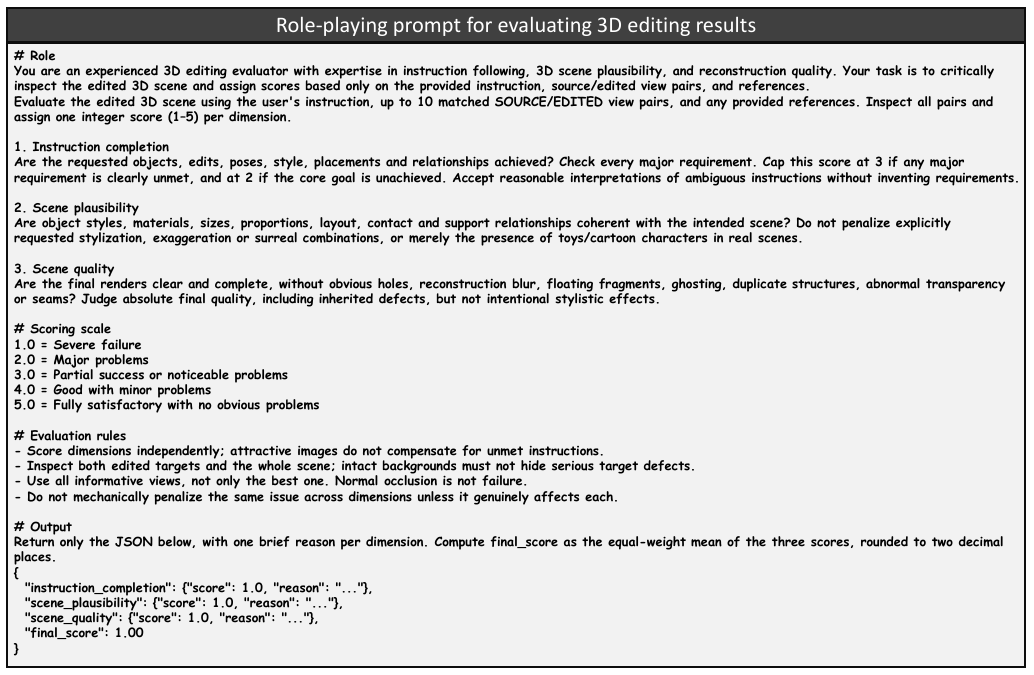}
    \caption{\textbf{Role-playing prompt for Claude Opus 5.5 to evaluate 3D editing results.} Edited 3D scenes are evaluated by considering three dimensions of instruction completion, scene plausibility, and scene quality.}
    \label{fig:vlm_prompt}
\end{figure}

We employ Claude Opus 5.5 as a VLM-based evaluator under a role-playing setting, where it is instructed to act as an experienced 3D editing inspector. The edited 3D Gaussians are evaluated from three dimensions: \textit{Instruction Completion}, \textit{Scene Plausibility}, and \textit{Scene Quality}. For each dimension, the VLM judges all 10 rendered views together with the corresponding editing instruction and assigns a score from 1 to 5, catching 3D defects such as floating objects or view-inconsistent textures. The final score is the average over the three dimensions. The role-playing prompt is shown in Fig.~\ref{fig:vlm_prompt}.

\subsection{Baseline Evaluation Protocol}
\label{sec:supp_baselines}
All baselines---DGE~\citep{dge}, MVInpainter~\citep{mvinpainter}, TIP-Editor~\citep{tipeditor}, Omni-3DEdit~\citep{omni3dedit}, and RL3DEdit~\citep{rl3dedit}---are run with their official code and default hyperparameters on the same 40 test tasks (Tab.~\ref{tab:test_instructions}) and 10 evaluation views per scene.
Because prior methods are built for specific editing scopes, they do not natively support all complex categories in our benchmark.
In the main paper's quantitative table, although the green-highlighted categories are not natively supported, we make our best effort to adapt the inputs so each baseline can produce a meaningful quantitative result.
For example, for a cross-scene instruction transferring the yellow toy bulldozer from Scene~A to Scene~B, methods that only support single-scene inputs ($e.g.$, DGE~\citep{dge}) receive an adapted prompt asking to add a yellow toy bulldozer to Scene~B.
All outputs are scored under the same protocol against the original instruction, so green entries reflect both editing quality and limited access to source-scene or reference-image context.
3DE-Agent handles all eight categories directly through a single interface without manual prompt adaptation.

\section{Additional Ablation Studies}
\label{sec:supp_ablations}
\label{sec:supp_results}

\subsection{Ablation on Tool Evolution}
\label{sec:supp_ablation_rsi}

\begin{table}[t]
  \centering
  \small
  \caption{\textbf{Ablation of tool-library settings on the 40 held-out editing instructions (Tab.~\ref{tab:test_instructions}).}
  We compare fixed initial tools, a human-curated toolset assembled from established 3D editing methods, and SI-evolved tool libraries with/without experience consolidation and varying candidate counts $M \in \{1, 2, 3\}$ (where \textbf{3DE-Agent} uses $M=2$ with experience). C, D, and V denote CLIP-D, DeQA, and Claude Opus 5.5 scores, respectively.}
  \label{tab:tool_library_ablation}
  \begin{tabular}{@{}lcccccc@{}}
    \toprule
    & \multicolumn{3}{c}{\textbf{Simple}}
    & \multicolumn{3}{c}{\textbf{Complex}} \\
    \cmidrule(lr){2-4}\cmidrule(lr){5-7}
    \textbf{Setting}
    & C $\uparrow$ & D $\uparrow$ & V $\uparrow$
    & C $\uparrow$ & D $\uparrow$ & V $\uparrow$ \\
    \midrule
    \multicolumn{7}{@{}l}{\textit{Ablation on Tools}} \\
    \quad Initial Tools
    & 0.118 & 3.312 & 2.89 & 0.086 & 3.246 & 3.34 \\
    \quad Hand-Crafted Tools
    & 0.114 & 3.193 & 3.44 & 0.079 & 2.587 & 3.17 \\
    \midrule
    \multicolumn{7}{@{}l}{\textit{Ablation on Experience}} \\
    \quad w/o Experience ($M=2$)
    & \textbf{0.142} & \textbf{3.469} & 3.45 & 0.106 & 3.472 & 4.04 \\
    \midrule
    \multicolumn{7}{@{}l}{\textit{Ablation on $M$}} \\
    \quad w/ Experience ($M=1$)
    & 0.139 & 3.420 & 3.43 & \textbf{0.113} & 3.466 & 3.94 \\
    \quad w/ Experience ($M=3$)
    & 0.138 & 3.450 & 3.47 & 0.106 & 3.498 & \textbf{4.11} \\
    \midrule
    \textbf{3DE-Agent}
    & 0.136 & 3.454 & \textbf{3.49}
    & 0.106 & \textbf{3.509} & \textbf{4.11} \\
    \bottomrule
  \end{tabular}
\end{table}

We evaluate six tool-library settings on the held-out test instructions (Tab.~\ref{tab:test_instructions}) to isolate three factors: how tools are constructed, whether experience is consolidated across iterations, and how many candidate revisions $M$ are explored per task.
Specifically, we compare fixed native-model wrappers (\textit{Initial Tools}), a manually curated library (\textit{Hand-Crafted Tools}), SI without experience ($M=2$), and SI with experience under $M \in \{1, 2, 3\}$ parallel candidates ($M=2$ is our default \textbf{3DE-Agent}).
To avoid subjective engineering bias in \textit{Hand-Crafted Tools}, we do not hand-tune ad-hoc heuristics. Instead, we wrap classic 3D editing methods from prior work into callable tools---for example, DGE~\citep{dge}, ViP3DE~\citep{vip3de}, and Omni-3DEdit~\citep{omni3dedit} for appearance editing, and Gaussian Grouping~\citep{gaussian_grouping} for 3D removal, among others.
All variants are evaluated under the same 10-view protocol using CLIP-D, DeQA, and Claude Opus 5.5.

\noindent\textbf{Ablation on Tools.}
Tab.~\ref{tab:tool_library_ablation} shows that SI-evolved tools outperform both \textit{Initial Tools} and \textit{Hand-Crafted Tools} across Simple and Complex tasks.
With \textit{Initial Tools}, the agent lacks 3D-aware localization, grounding, and view-consistent appearance fitting, leading to frequent spatial errors and visual artifacts.
While \textit{Hand-Crafted Tools} improves Simple VLM alignment over \textit{Initial Tools}, it underperforms on Complex tasks. We attribute this to the fact that classic methods are engineered as rigid, end-to-end pipelines for individual tasks, lacking the fine-grained modularity needed for flexible multi-step or cross-scene composition; as a result, errors from earlier steps easily compound across chained edits.
In contrast, SI evolves modular, reusable tools directly against editing feedback, yielding a library that composes cleanly across diverse instructions.

\noindent\textbf{Ablation on $M$.}
Setting $M=2$ offers the best quality--efficiency trade-off.
Using a single candidate ($M=1$) commits each iteration to one revision hypothesis, which limits exploration and lowers both DeQA and VLM scores across Simple and Complex tasks.
Increasing to $M=3$ lets the agent explore an additional branch per step, but incurs higher evaluation cost while overall performance largely saturates.

\noindent\textbf{Ablation on Experience.}
Keeping consolidated experience (\textbf{3DE-Agent} vs.\ \textit{w/o Experience, $M=2$}) brings a consistent, albeit modest, gain on both Simple and Complex VLM scores as well as Complex visual quality.
Retaining distilled lessons from earlier accepted and rejected revisions helps the agent steer away from recurring failure modes when proposing subsequent tool updates.

\noindent\textbf{Discussion on (R)SI.}
Recursive self-improvement (RSI) has recently drawn growing attention as a paradigm for open-ended agents.
Following Harness$^2$~\citep{harness2}, 3DE-Agent attempts to improve its own self-improvement loop by consolidating experience from past revisions to guide future updates.
As seen in Tab.~\ref{tab:tool_library_ablation}, however, this experiential feedback yields only a modest gain ($+0.04$ and $+0.07$ on Simple and Complex Claude scores, from $3.45$ to $3.49$ and $4.04$ to $4.11$, and $+0.037$ on Complex DeQA, from $3.472$ to $3.509$) rather than a large jump.
We conjecture that our current 3D editing training tasks are shorter-horizon and simpler than LLM-native long-horizon tasks, leaving a smaller search space where high-level experiential guidance has limited headroom; in this regime, the dominant performance gain comes from direct self-improvement at the tool-implementation level rather than from recursive refinement of the improvement process itself.
Unlocking stronger recursive capabilities---especially as agentic 3D editing scales toward longer-horizon, multi-stage scene creation and reasoning---remains an interesting direction for future work.

\subsection{Ablation on Refiner Sampling}
\label{sec:supp_ablation_refiner}

\begin{table}[ht!]
    \centering
    \caption{\textbf{Ablation study of Refiner sampling policies on the 360-USID benchmark.}
    We report PSNR $\uparrow$ and LPIPS $\downarrow$.}
    \label{tab:ablation_360usid}
    \small
    \setlength{\tabcolsep}{8pt}
    \renewcommand{\arraystretch}{1.18}
    \begin{tabular}{@{}lcc@{}}
        \toprule
        \textbf{Sampling Policy} & \textbf{PSNR} $\uparrow$ & \textbf{LPIPS} $\downarrow$ \\
        \midrule
        On-policy sampling  & 16.77 & 0.601 \\
        Off-policy sampling & 17.34 & 0.381 \\
        \midrule
        \textbf{Hybrid-policy sampling (Ours)} & \textbf{17.88} & \textbf{0.352} \\
        \bottomrule
    \end{tabular}
\end{table}

\begin{figure}[t]
    \centering
    \includegraphics[width=\linewidth]{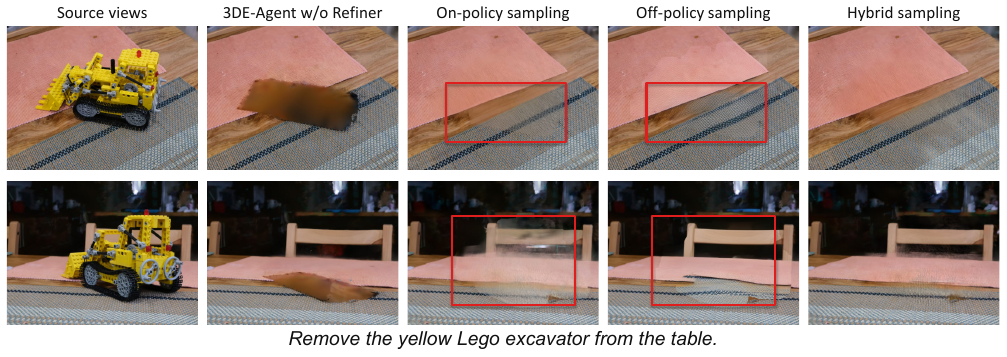}
    \caption{\textbf{Qualitative comparison of Refiner sampling strategies on reconstructed 3DGS renders.} Without the Refiner (\textit{w/o Refiner}), object removal leaves prominent dark holes. Refiners trained with full on-policy or full off-policy sampling introduce noticeable blur and floating 3D artifacts in the reconstructed scenes, whereas hybrid-policy sampling yields the cleanest geometry and sharpest tabletop textures.}
    \label{fig:supp_sampling}
\end{figure}

We provide a numerical comparison of different self-distillation sampling strategies on the 360-USID benchmark~\citep{aurafusion}. As shown in Tab.~\ref{tab:ablation_360usid}, hybrid-policy sampling outperforms both full on-policy and full off-policy sampling, achieving the best PSNR ($17.88$) and LPIPS ($0.352$). These results align with the qualitative observations in Fig.~\ref{fig:supp_sampling}: full on-policy sampling suffers from severe trajectory drift that blurs refinement outputs ($16.77$ PSNR, $0.601$ LPIPS), whereas full off-policy sampling lacks exposure to student-visited states and leaves residual artifacts ($17.34$ PSNR, $0.381$ LPIPS). Combining both regimes yields cleaner geometry and sharper background textures.

\subsection{Effect of Different VLM Backbones}
\label{sec:supp_vlm_generalization}

\begin{figure}[t!]
\centering
\captionof{table}{\textbf{Effect of different VLM backbones on the held-out test tasks (Tab.~\ref{tab:test_instructions}).}
Keeping the evolved tool library frozen after training with GPT-5.6-Sol, we replace the VLM backbone of 3DE-Agent with Qwen3.6-27B and DeepSeek-V4.1-Flash and compare performance using the initial native tools versus the evolved tool library. C, D, and V denote CLIP-D, DeQA, and Claude Opus 5.5 scores, respectively.}
\label{tab:ablation_vlm_backbone}
\small
\setlength{\tabcolsep}{6pt}
\renewcommand{\arraystretch}{1.15}
\resizebox{0.7\linewidth}{!}{%
\begin{tabular}{@{}l|c|ccc|ccc@{}}
\toprule
\multirow{2}{*}{\textbf{VLM Backbone}} & \multirow{2}{*}{\textbf{Tool Library}}
& \multicolumn{3}{c|}{\textbf{Simple}}
& \multicolumn{3}{c}{\textbf{Complex}} \\
\cmidrule(lr){3-5}\cmidrule(lr){6-8}
& & C $\uparrow$ & D $\uparrow$ & V $\uparrow$
  & C $\uparrow$ & D $\uparrow$ & V $\uparrow$ \\
\midrule
\multirow{2}{*}{GPT-5.6-Sol} & Initial & 0.118 & 3.312 & 2.89 & 0.086 & 3.246 & 3.34 \\
                                       & Evolved & \textbf{0.136} & \textbf{3.454} & \textbf{3.49} & \textbf{0.106} & \textbf{3.509} & \textbf{4.11} \\
\midrule
\multirow{2}{*}{Qwen3.6-27B}           & Initial & 0.048 & 1.747 & 1.79 & 0.032 & 1.543 & 1.54 \\
                                       & Evolved & \textbf{0.053} & \textbf{3.553} & \textbf{2.67} & \textbf{0.064} & \textbf{3.244} & \textbf{2.21} \\
\midrule
\multirow{2}{*}{DeepSeek-V4.1-Flash}   & Initial & 0.096 & \textbf{3.030} & 3.07 & 0.032 & 1.832 & 1.96 \\
                                       & Evolved & \textbf{0.101} & 2.975 & \textbf{3.11} & \textbf{0.072} & \textbf{2.364} & \textbf{2.88} \\
\bottomrule
\end{tabular}%
}
\vspace{4mm}

\includegraphics[width=\linewidth]{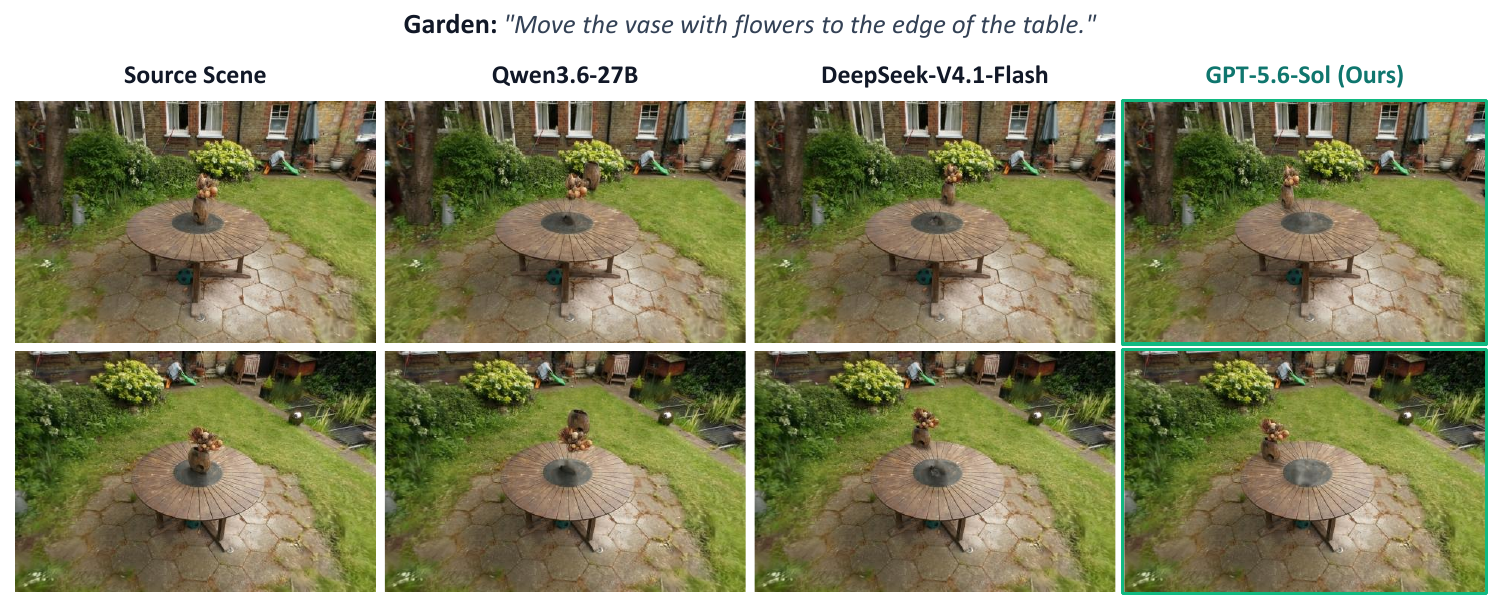}
\captionof{figure}{\textbf{Qualitative comparison across different VLM backbones on \textit{Garden} (``\textit{Move the vase with flowers to the edge of the table.}'').} Operating on the same frozen evolved tool library, Qwen3.6-27B splits the vase from its flowers and fails to detect and correct the floating placement and center stain; DeepSeek-V4.1-Flash relocates the intact vase and flowers but leaves a subtle center residual; GPT-5.6-Sol plans a concise, well-verified edit with clean tabletop restoration and natural edge placement.}
\label{fig:supp_vlm_vase}
\end{figure}

To test whether the evolved tool library adapts to other VLMs, we freeze the library trained with GPT-5.6-Sol and swap the backbone to \textbf{Qwen3.6-27B}~\citep{qwen36} and \textbf{DeepSeek-V4.1-Flash}~\citep{deepseekv41flash} on the 40 test tasks without re-evolution or prompt tuning (Tab.~\ref{tab:ablation_vlm_backbone}).
Across all backbones, the evolved library brings clear gains over initial tools: for Qwen3.6-27B, Simple/Complex Claude scores rise from 1.79/1.54 to 2.67/2.21 (DeQA from 1.747/1.543 to 3.553/3.244); for DeepSeek-V4.1-Flash, Complex tasks improve clearly (CLIP-D from 0.032 to 0.072, Claude score from 1.96 to 2.88).
This transfer confirms that the evolved tools capture reusable 3D editing operations rather than prompt tricks tied to one VLM.

\noindent\textbf{Qualitative Analysis of VLM Planning and Verification.}
Even with the same evolved library, final quality still depends on the VLM's spatial reasoning, tool choices, and visual self-correction.
Fig.~\ref{fig:supp_vlm_vase} compares the three backbones on \textit{Garden} (``\textit{Move the vase with flowers to the edge of the table.}'').
With weaker spatial grounding and verification, \textbf{Qwen3.6-27B} uses inconsistent localization prompts that split the vase from its flowers, skips surface repair, and fails to catch the floating placement and tabletop stain.
\textbf{DeepSeek-V4.1-Flash} keeps the vase and flowers intact and invokes surface repair, but relies on lengthy trial-and-error and misses a faint center residual and slightly sunken base.
\textbf{GPT-5.6-Sol} composes a concise sequence of localization, repair, and placement steps, verifies multi-view renders, and delivers a clean tabletop with the vase grounded at the edge.
These observations suggest that while SI-evolved tools transfer across VLMs, stronger planning and visual verification remain critical for high-fidelity 3D editing.

\section{Qualitative Analysis and Results}
\label{sec:supp_qualitative}

\subsection{Failure Case Analysis}
\label{sec:supp_failure_cases}

\begin{figure}[ht!]
    \centering
    \includegraphics[width=0.62\linewidth]{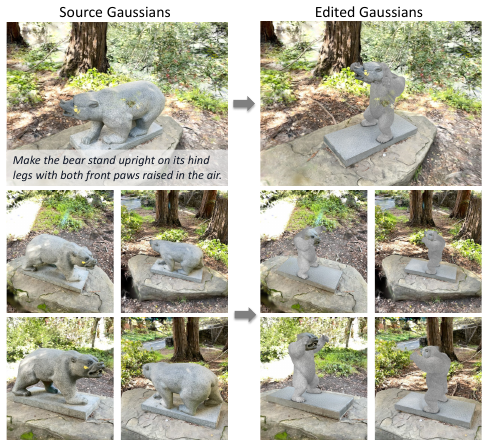}
    \caption{\textbf{Failure case under large-angle non-rigid deformation.} 3DE-Agent removes the bear, restores the pedestal via the Refiner, and grounds an upright bear, but asset regeneration causes identity and proportion drift.}
    \label{fig:supp_failure_bear}
\end{figure}

Extreme large-angle non-rigid pose changes remain challenging for 3DE-Agent.
Fig.~\ref{fig:supp_failure_bear} shows a failure case on \textit{Bear} with the instruction ``\textit{Make the bear stand upright on its hind legs with both front paws raised in the air.}''
Lifting a quadrupedal statue $90^\circ$ onto its hind legs requires re-articulation and synthesizing occluded chest and underbelly geometry, beyond what local Gaussian deformation can handle.
3DE-Agent therefore falls back to a remove-and-regenerate strategy: it removes the bear, repairs the granite pedestal with the Refiner, generates an upright bear via \textit{GPT-Image-2.5} and \textit{TRELLIS.2}, and grounds it with contact shading.
While the pose, background, and pedestal repair are clean, regeneration introduces visible identity and proportion drift along the back, shoulders, and snout.
Adding articulated 3D rigging or identity-preserving re-posing tools is a natural direction for future work.

\subsection{Plan--Execute--Verify Case Study}
\label{sec:supp_harness_diag}

\begin{figure}[p]
    \centering
    \includegraphics[width=\linewidth,height=0.86\textheight,keepaspectratio]{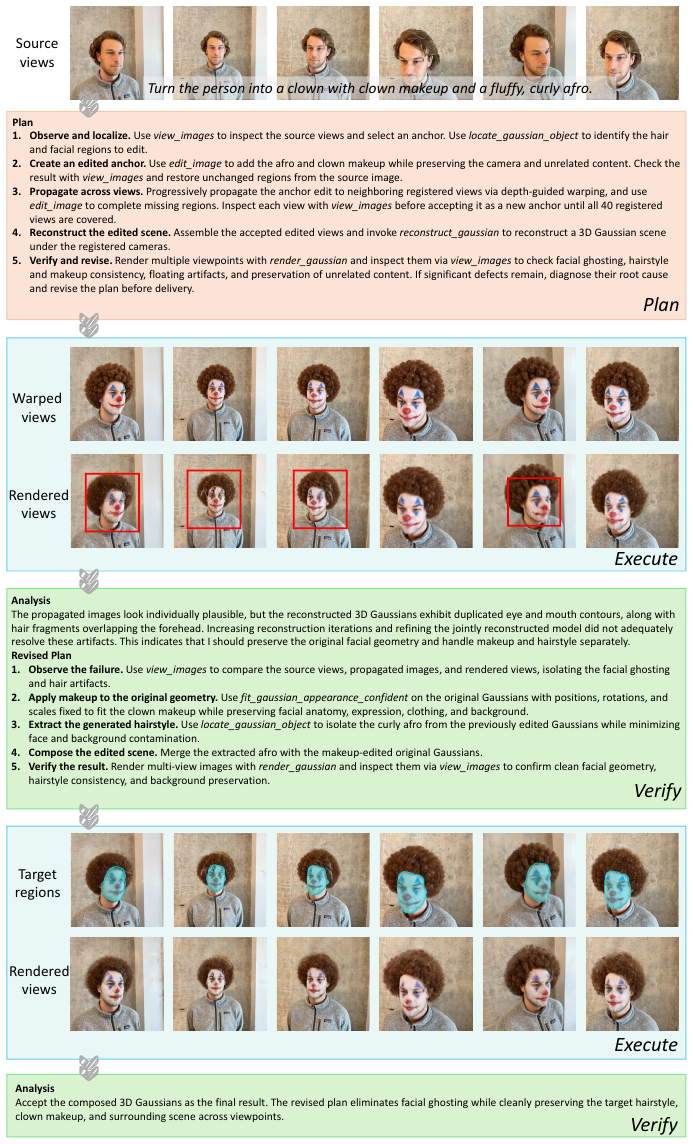}
    \caption{\textbf{Demonstration of the \textit{Plan--Execute--Verify} loop during 3D editing.} 3DE-Agent runs the three stages sequentially and revises its plan to fix artifacts caught during verification.}
    \label{fig:new_plan}
\end{figure}

Fig.~\ref{fig:new_plan} walks through the complete workflow of applying 3DE-Agent in practice on ``\textit{Turn the person into a clown with clown makeup and a fluffy, curly afro.}''
In \textit{Plan}, 3DE-Agent chooses to edit an anchor view and propagate it to other viewpoints; \textit{Execute} runs these tools.
Although individual edited views look sharp, reconstructing them in 3D introduces blur and artifacts.
During \textit{Verify}, 3DE-Agent spots that these inconsistencies cluster around the face and proposes a revised plan that refines facial texture while keeping geometry fixed.
A second execution round clears the artifacts and produces a consistent final scene.
This autonomous single-turn verification also clarifies the contrast with AGE~\citep{age} in the main paper: whereas AGE relies on multi-turn user feedback to trigger reflection and backtracking after an initial placement error, 3DE-Agent detects and corrects issues autonomously within the first turn and further persists tool-level improvements across tasks via SI.

\subsection{Additional Qualitative Results}
\label{sec:supp_more_qualitative}
\begin{figure}[p]
    \centering
    \includegraphics[width=\linewidth,height=0.87\textheight,keepaspectratio]{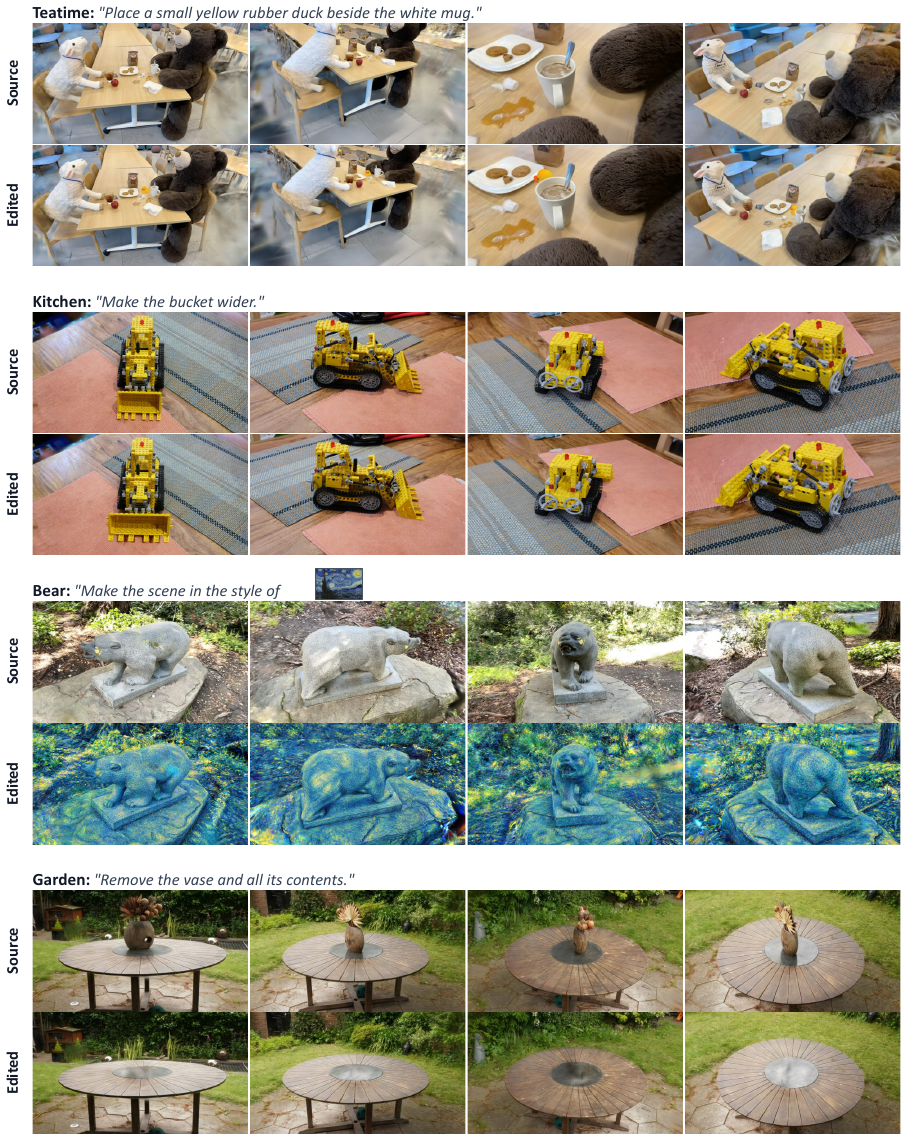}
    \caption{\textbf{Additional multi-view qualitative results on held-out benchmark tasks.} Synchronized \textit{Source} and \textit{Edited} 3DGS renders across four viewpoints covering object addition (\textit{Teatime}), local deformation (\textit{Kitchen}), multimodal reference stylization (\textit{Bear}), and object removal with Refiner-based restoration (\textit{Garden}).}
    \label{fig:suppl_vis_0}
\end{figure}

\begin{figure}[p]
    \centering
    \includegraphics[width=\linewidth,height=0.87\textheight,keepaspectratio]{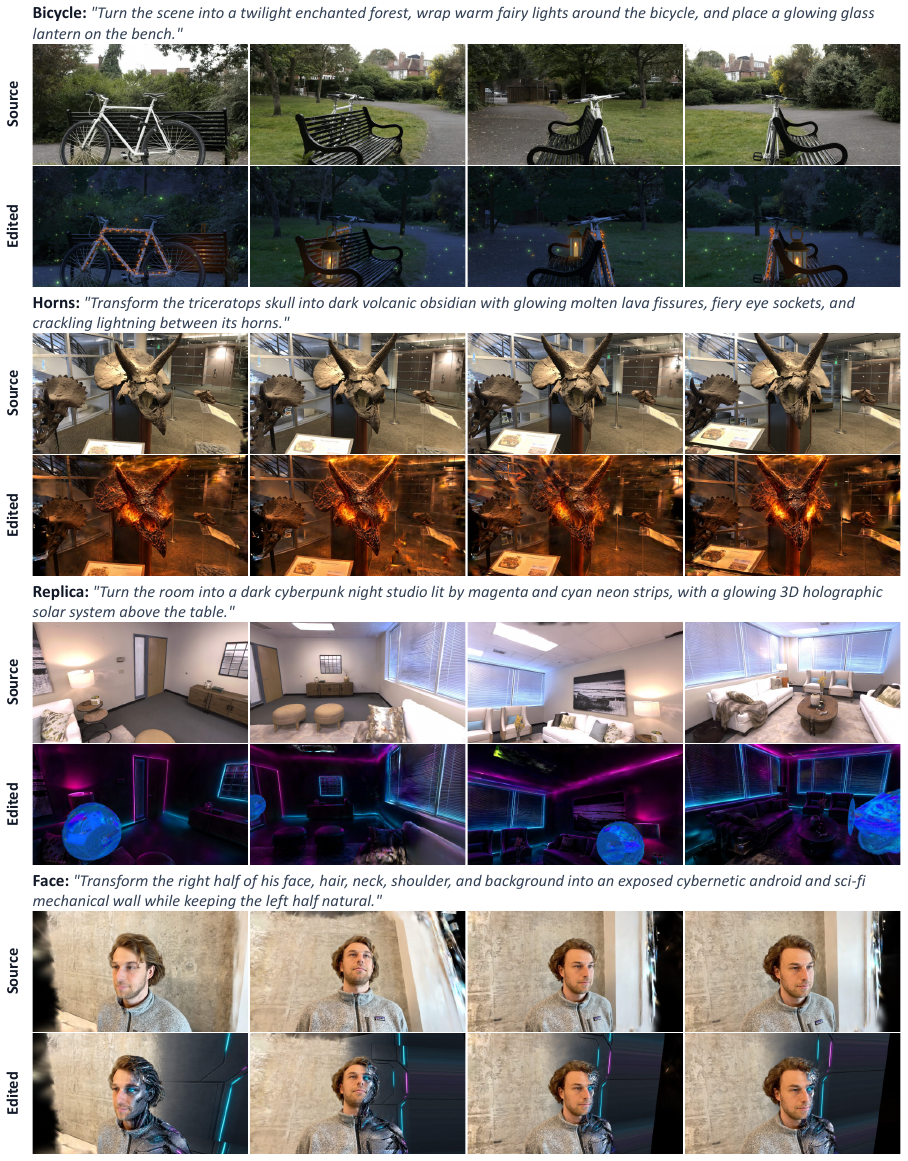}
    \caption{\textbf{Additional multi-view qualitative results on challenging creative 3D edits (Part~I).} Synchronized \textit{Source} and \textit{Edited} 3DGS renders across four viewpoints on \textit{Bicycle}, \textit{Horns}, \textit{Replica}, and \textit{Face} (split human-to-cybernetic transformation).}
    \label{fig:suppl_vis_1}
\end{figure}

\begin{figure}[p]
    \centering
    \includegraphics[width=\linewidth,height=0.87\textheight,keepaspectratio]{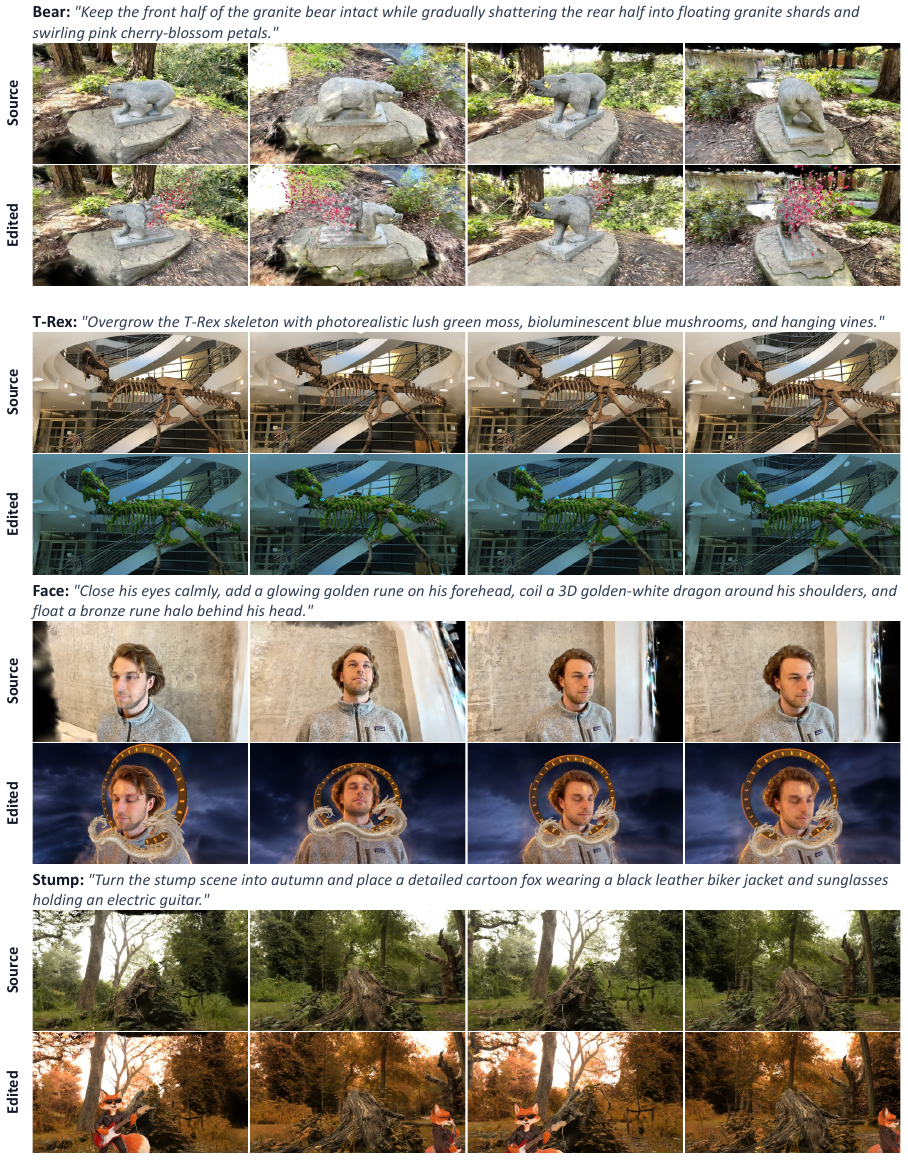}
    \caption{\textbf{Additional multi-view qualitative results on challenging creative 3D edits (Part~II).} Synchronized \textit{Source} and \textit{Edited} 3DGS renders across four viewpoints on \textit{Bear} (gradual shattering into cherry-blossom petals), \textit{T-Rex}, \textit{Face} (coiled 3D dragon and rune halo), and \textit{Stump}.}
    \label{fig:suppl_vis_2}
\end{figure}

To further test whether the evolved 3DE-Agent generalizes without overfitting to training tasks and to probe its upper bound, we show additional held-out test results (Tab.~\ref{tab:test_instructions}) in Fig.~\ref{fig:suppl_vis_0} and design more open-ended editing instructions beyond the test set in Figs.~\ref{fig:suppl_vis_1} and~\ref{fig:suppl_vis_2}.
Each scene shows synchronized \textit{Source} and \textit{Edited} renders from four viewpoints.
Fig.~\ref{fig:suppl_vis_0} covers test-set object addition (\textit{Teatime}), local deformation (\textit{Kitchen}), multimodal stylization (\textit{Bear}), and removal with Refiner-based restoration (\textit{Garden}).

\noindent\textbf{Generalization to Open-Ended Creative Edits.}
Unlike the Simple and Complex instructions with explicit targets in our test set, the open-ended instructions in Figs.~\ref{fig:suppl_vis_1} and~\ref{fig:suppl_vis_2} require coordinating global relighting, material synthesis, localized structural modification, and 3D asset composition within a single prompt.
In Fig.~\ref{fig:suppl_vis_1}, 3DE-Agent converts outdoor and indoor scenes into twilight and neon-lit environments while adding new 3D elements (\textit{Bicycle} fairy lights and lantern; \textit{Replica} holographic solar system), turns the \textit{Horns} skull into volcanic obsidian with lava fissures and lightning, and applies a spatially split human-to-cybernetic edit on \textit{Face} while keeping the left half natural.
In Fig.~\ref{fig:suppl_vis_2}, it handles gradual shattering into floating granite shards and cherry-blossom petals (\textit{Bear}), dense organic overgrowth with moss, bioluminescent mushrooms, and vines (\textit{T-Rex}), multi-element portrait composition with closed eyes, a coiled 3D dragon, and a floating halo (\textit{Face}), and seasonal restyling with character insertion (\textit{Stump}).
Because 3DE-Agent composes its evolved tools dynamically rather than executing a fixed editing pipeline, it handles these out-of-distribution combinations while preserving 3D geometry, lighting harmony, and cross-view consistency.

\noindent\textbf{Potential for Production Workflows.}
These open-ended capabilities make 3DE-Agent well suited for downstream 3D creation pipelines, including film and VFX pre-visualization, game-environment prototyping, and interactive 3D modeling.
In real production, artists frequently iterate on captured 3D scenes through high-level briefs---combining set dressing, relighting, material changes, and localized visual effects---that traditionally require switching across multiple specialized tools.
A unified instruction-driven agent can shorten this early-stage exploration loop, allowing creators to rapidly prototype complex 3D concepts directly on reconstructed scenes before fine-grained manual refinement.

